\documentclass[10pt,twocolumn,letterpaper]{article}

\usepackage[pagenumbers]{cvpr}      

\usepackage{cuted} 

\usepackage{currfile} 

\usepackage{caption} 
\usepackage{pifont} 
\usepackage{multirow} 
\usepackage{colortbl} 
\usepackage{pgfplots} 
\usepackage{ulem}
\pgfplotsset{compat=1.17}
\usetikzlibrary{arrows.meta, patterns, calc, positioning, fit, backgrounds, shapes.geometric, decorations.pathreplacing} 
\usetikzlibrary{svg.path} 
\definecolor{tkInk}{HTML}{1E293B}
\definecolor{tkLine}{HTML}{64748B}
\definecolor{tkMuted}{HTML}{94A3B8}
\definecolor{tkFrame}{HTML}{F8FAFC}
\definecolor{tkFrameLine}{HTML}{CBD5E1}
\definecolor{tkVit}{HTML}{4F6D8F}
\definecolor{tkFeat}{HTML}{2563EB}
\definecolor{tkRay}{HTML}{A87B3D}
\definecolor{tkAttn}{HTML}{7D5A8A}
\definecolor{tkTok}{HTML}{059669}
\definecolor{tkTask}{HTML}{475569}
\definecolor{tkA}{HTML}{2563EB}
\definecolor{tkB}{HTML}{E11D48}
\definecolor{tkC}{HTML}{059669}
\definecolor{tkD}{HTML}{D97706}
\definecolor{tkCar}{HTML}{E2E8F0}
\definecolor{tkCarLine}{HTML}{94A3B8}

\definecolor{myblue}{rgb}{0.19, 0.55, 0.91}
\definecolor{myred}{rgb}{0.82, 0.1, 0.26}
\definecolor{MyGreen}{RGB}{0, 104, 55} 
\definecolor{MyRed}{RGB}{248, 3, 7} 
\definecolor{MyYellow}{RGB}{180, 180, 0} 
\newcommand{\cmark}{{\textcolor{MyGreen}{\ding{51}}}}%
\newcommand{\xmark}{{\textcolor{MyRed}{\ding{55}}}}%
\newcommand{\SG}[1]{{\color{black}#1}}

\definecolor{claudeblue}{HTML}{3B82F6}

\newcommand{\titletext}{Lord of the Rigs: One Tokenizer to Drive Them All\\

}
\newcommand{\method}{LoRD}

\makeatletter
\newcommand\myparagraph{\@startsection{paragraph}{4}{\z@}%
    {-6\p@ \@plus -3\p@ \@minus -3\p@}%
    {-0.5em \@plus -0.22em \@minus -0.1em}%
    {\normalfont\normalsize\itshape}}
\makeatother

\makeatletter
\renewcommand{\myparagraph}{%
  \@startsection{paragraph}{4}%
  {\z@}{1.0ex \@plus 0.5ex \@minus 0.2ex}{-1em}%
  {\normalfont\normalsize\bfseries}%
}
\makeatother

\definecolor{cvprblue}{rgb}{0.21,0.49,0.74}
\usepackage[pagebackref,breaklinks,colorlinks,allcolors=cvprblue]{hyperref}

\def\confName{CVPR}
\def\confYear{2027}

\title{\titletext}

\author{Nicolas Sereyjol-Garros$^{1,2}$ \quad Nermin Samet$^{1}$ \quad Alexandre Boulch$^{1}$\\
Renaud Marlet$^{1,2}$ \quad Vincent Lepetit$^{2}$\\[4pt]
$^{1}$Valeo.ai, Paris, France\\
$^{2}$LIGM, CNRS, Univ Gustave Eiffel, ENPC, Institut Polytechnique de Paris, France
}

\begin{document}
\maketitle
\input{fig/teaser_generalization_dev}
\begin{abstract}

Vision-centric autonomous driving models are typically developed for fixed camera configurations, limiting their generalization to vehicles with different camera rigs.
Existing geometry-based approaches rely on explicit spatial representations that constrain architectural scalability, while geometry-agnostic models often struggle with camera variations.
We introduce \method, a scalable transformer-based scene tokenizer that encodes arbitrary camera configurations into a fixed-size set of latent tokens.
\method{} operates on canonical virtual cameras to improve robustness to intrinsic variations
.
We pretrain it by combining geometry-aware pretraining with camera-rig augmentation to learn spatially grounded representations without explicit geometric transformations at inference.
Our experiments demonstrate that \method{} significantly improves cross-rig generalization across three distinct downstream tasks: 3D object detection, BEV vehicle segmentation, and end-to-end trajectory planning, on real-world and synthetic datasets. The code is available at https://github.com/valeoai/lord.
\end{abstract}    
\section{Introduction}
\label{sec:intro}

Vision-centric driving systems typically assume fixed camera rigs, whereas real-world platforms vary widely in camera count, placement, orientation, and intrinsics. 
Because collecting data for each new setup is prohibitively costly, scalable deployment demands a unified visual representation that generalizes to unseen rigs without retraining while remaining applicable to a broad range of downstream tasks ranging from 3D perception to end-to-end driving.

Multi-camera driving methods typically use camera calibration to project image features into a Bird's-Eye View~(BEV) space~\cite{philion2020Lift} for BEV segmentation~\cite{philion2020Lift, chambon2024pointbev}, 3D detection~\cite{huang2021bevdet, li2022BEVFormer}, forecasting~\cite{hu2021fiery}, and end-to-end planning~\cite{hu2023uniad}. Although built for fixed rigs, their geometric inductive biases offer inherent viewpoint robustness that can be further improved via virtual unified rigs~\cite{li2025UniDrive} or feature modulation pretraining~\cite{kuang2026CoIn3D}.

Despite this progress, we identify two fundamental challenges that remain insufficiently addressed: \textit{architectural scalability} and \textit{robustness to camera intrinsic variations}. 

First, scalability favors flexible architectures over rigid geometric ones. Geometry-grounded approaches build on specialized projections, e.g., depth-based lifting~\cite{philion2020Lift} or structured BEV queries~\cite{li2022BEVFormer}, which lock the representation into a predefined structure whose cost grows with spatial range and resolution. By contrast, vision foundation models~\cite{jin2025lvsm,wang2025vggt, jiang2025rayzer} and compact 
encoders~\cite{yang2025towards} show that transformers can learn scene representations with minimal explicit geometry.

Second, explicit calibration does not make a model robust to camera intrinsics changes by itself. These changes alter the apparent scene scale and may harm the mapping from visual features to metric geometry~\cite{yin2023Metric3D}.
Geometry-agnostic models risk overfitting to the training intrinsics, and geometry-grounded pipelines inherit this sensitivity through their learned features and depth estimates. 

To address these challenges, we introduce \method{}, a scalable scene tokenizer, 
that encodes arbitrary camera configurations into a fixed-size set of latent scene tokens. 
 
To handle intrinsic variations, a \textit{canonical virtual-camera} module reprojects each image into virtual views covering the original field of view. 
This yields a consistent input space across training and inference. 
Since our tokenizer treats views as a set, it accommodates additional views without architectural changes and outputs a fixed-size representation regardless of the rig.

Another key insight is to decouple geometric grounding from the inference-time architecture. Instead of imposing spatial structure through explicit geometric transformations, we pretrain the tokenizer with a \textit{geometry-aware objective} that decodes BEV features from the scene tokens and aligns them with reference BEV features. This instills spatial understanding while allowing free camera-pose augmentation. Our pretrained tokenizer thus produces spatially grounded representations without depth lifting, image-to-BEV projection, or BEV bottlenecks.

Our main contributions are summarized as follows:

\begin{itemize}
    \item we introduce \method{}, a scene tokenizer built on a scalable set-based transformer,
    that encodes any camera rig into a fixed-size set of latent tokens, with canonical virtual cameras for robustness to intrinsic variations;
    \item we propose a geometry-aware pretraining strategy with camera-rig augmentation that yields spatially grounded representations without depth lifting, image-to-BEV projection, or BEV bottlenecks in the architecture;
    \item we significantly improve cross-rig generalization on BEV vehicle segmentation, 3D object detection, and end-to-end trajectory planning, on real-world datasets and a controlled synthetic multi-rig benchmark.
\end{itemize}
\section{Related Work}
\label{sec:related}

Vision-centric driving methods commonly rely on explicit spatial representations such as BEV~\cite{hu2023uniad,jiang2023vad,Weng2024paradrive} or triplanes~\cite{ivanovic2025efficient}, built from calibrated depth-based lifting~\cite{philion2020Lift,huang2021bevdet} or pinhole projection~\cite{li2022BEVFormer,chambon2024pointbev,harley2023simple}. Attention-based methods~\cite{bartoccioni2023lara,liu2022petr,zhou2022cross,chitta2022transfuser} learn the image-to-3D mapping instead, but still keep an explicit geometric representation. 
These representations ease spatial reasoning and handle pose variations through calibrated projection and geometric augmentation, but their specialized components and spatial structures  computational cost grows with range and resolution.\\
Recent driving architectures increasingly adopt transformer designs, without explicit geometric representations~\cite{jia2025drivetransformer,wang2025alpamayo,xiong2026recogdrive,zhou2025autovla}. In particular, compact latent token sets~\cite{kirby2026Driving,yang2025towards} decouple representation size from spatial grid resolution and extent.
Similar learned scene representations scale well in novel-view synthesis~\cite{jin2025lvsm,jiang2025rayzer,sajjadi2022scene}. 
Yet their generalization across camera configurations remains largely unexplored: some omit camera parameters~\cite{yang2025towards,chitta2022transfuser}, others assume a fixed number of cameras~\cite{kirby2026Driving}.
Our work bridges these two directions by learning a compact, fixed-size scene representation that retains the spatial grounding of geometric approaches without relying on explicit geometric structures within the tokenizer architecture.

\myparagraph{Generalization to unseen camera configurations}
has recently attracted growing attention. 
In monocular 3D detection, CHARM3R~\cite{kumar2025charm3r} handles camera height variations by combining depth estimates with complementary error trends, and MonoIA~\cite{zhang2026monoia} models the focal length and metric depth relationship to generalize across focal lengths.
Other approaches follow two opposite strategies.
The first diversifies training by synthesizing novel viewpoints~\cite{klinghoffer2023towards}, e.g.,  CoIn3D~\cite{kuang2026CoIn3D} pairs camera-aware feature modulation with 3DGS-based augmentation, and VR-Drive~\cite{cho2025VRDrive} renders novel views from feed-forward 3D Gaussians to improve planning robustness.
These methods require a dedicated view-synthesis mechanism. 
The second strategy maps observations into a canonical camera space. UniDrive~\cite{li2025UniDrive} reprojects images onto a unified virtual rig, but its viewpoint translation relies on depth assumptions prone to projection errors, and AnyCamVLA~\cite{heo2026AnyCamVLA} adapts observations to a reference viewpoint with a novel-view synthesis model at inference.

Our approach draws on both strategies. Pose robustness comes mainly from geometric pretraining and BEV-space augmentation, and a lightweight novel-view synthesis model~\cite{rahary2026one} is used only to augment camera height during training.

We restrict canonicalization to camera intrinsics and handle extrinsic generalization through geometric pretraining. We decompose each input view into virtual cameras that share its optical center but differ in orientation and use canonical intrinsics. These views are generated via rotation-induced homographies, without depth estimation or learned view synthesis at inference. This yields a depth-independent mapping to canonical intrinsics, akin to the focal-length normalization of Metric3D~\cite{yin2023Metric3D}, and naturally supports an arbitrary number of input views through our set-based tokenizer.

\myparagraph{Geometry-aware pretraining.}
Pretraining with geometric supervision and foundation-model distillation is an effective way to learn spatially meaningful representations. ScaLR~\cite{puy2024three, samet2026igloss} transfers knowledge from pretrained image encoders to LiDAR networks by aligning features across modalities, while OccFeat~\cite{sirko2024occfeat} pretrains camera-based BEV segmentation networks by combining occupancy prediction with visual feature distillation. Both show the benefit of injecting geometric and semantic supervision into representation learning.

More closely related to cross-rig generalization, BEV-Forcing~\cite{azevedo2026towards} introduces an auxiliary BEV prediction objective to improve the geometric understanding of driving vision-language-action models. It distills occupancy maps predicted by SimpleBEV~\cite{harley2023simple}, transferring spatial knowledge from an explicitly geometric teacher to a geometry-agnostic backbone. However, its supervision depends on the predictions of a learned BEV model, whose accuracy may be affected by unseen camera configurations. 

In contrast, our pretraining targets are constructed by projecting visual features from a pretrained ViT onto LiDAR observations and aggregating them into BEV cells. The tokenizer is trained to decode these geometrically aligned BEV features from its latent scene tokens. This provides a spatial learning signal grounded in measured 3D geometry, rather than predictions from a rig-dependent BEV teacher. Combined with camera-rig augmentation, our pretraining encourages generalization to unseen configurations while allowing the BEV decoder to be discarded after pretraining, leaving a compact scene representation without explicit BEV transformations at inference.
\input{fig/tokenizer}
\section{Method}
\label{sec:method}

\paragraph{Problem formulation.}
Let $\mathcal{R}=\{(I_n,K_n,R_n,\mathbf{t}_n)\}_{n=1}^{N}$ denote a camera rig with $N$ images, where $K_n$ contains the camera intrinsics and $(R_n,\mathbf{t}_n)$ specifies the camera-to-ego transformation of the $n$-th camera. Our goal is to learn a scene encoder $\Phi_\theta$ that maps any such rig to a fixed-size latent representation:
\begin{equation*}
    Z=\Phi_\theta(\mathcal{R})\in\mathbb{R}^{L\times D} \> ,
    \label{eq:scene_encoder}
\end{equation*}
where the number of scene tokens $L$ is independent of the number and configuration of input cameras. As illustrated in \autoref{fig:tokenizer}, \method{} combines canonical virtual cameras with a set-based scene tokenizer (\autoref{sec:architecture}). We then introduce geometry-aware pretraining to make its latent tokens sensitive to camera pose without imposing an explicit geometric representation on the encoder (\autoref{sec:pretraining}), before adapting the pretrained representation to downstream perception and driving tasks (\autoref{sec:finetuning}).

\subsection{Rig-agnostic architecture}
\label{sec:architecture}

\myparagraph{Canonical virtual cameras.}
\label{sec:canonical_cams}
Differences in camera intrinsics change the apparent scale and field of view of the scene. To reduce this variation, we reproject each input image into a set of $M_n$ virtual views that share canonical intrinsics $K_c$. Each virtual camera keeps the optical center of its source camera and differs from it only in orientation. After lens undistortion, each virtual view is therefore obtained through a depth-independent homography.

For source camera $n$ and virtual view $j$, let $\Delta R_{n,j}\in\mathrm{SO}(3)$ map directions from the source-camera coordinate frame to that of the virtual camera. The source-to-virtual image homography $H_{n,j}$ and image $\widetilde I_{n,j}$ are defined by:
\begin{equation*}
    H_{n,j}=K_c\,\Delta R_{n,j}\,K_n^{-1} \> ,
    \qquad
    \widetilde I_{n,j}(\mathbf{u})
    =I_n\!\left(\pi\!\left(H_{n,j}^{-1}\bar{\mathbf{u}}\right)\right) \> ,
    \label{eq:canonical_homography}
\end{equation*}
where $\bar{\mathbf{u}}$ is the homogeneous coordinate of pixel $\mathbf{u}$, and $\pi$ denotes conversion to inhomogeneous image coordinates followed by image sampling. 
The virtual camera has rotation $\widetilde R_{n,j}=R_n\Delta R_{n,j}^{\top}$ and center $\widetilde{\mathbf{t}}_{n,j}=\mathbf{t}_n$ in the ego frame. Virtual-camera orientations and numbers are selected automatically to cover the source image's field of view with limited overlap given $K_c$; pixels mapping outside the source image are filled with its mean color. All resulting views therefore share the same intrinsics during training and inference, without requiring depth estimation or learned view synthesis for canonicalization.

Let $\mathcal{V}=\{(\widetilde I_j,K_c,\widetilde R_j,\widetilde{\mathbf{t}}_j)\}_{j=1}^{M}$ denote the collection of canonical views from all cameras, with $M=\sum_{n=1}^{N}M_n$. Both $N$ and $M$ may vary across rigs.

\myparagraph{Geometry-conditioned scene tokenization.}
\label{sec:tokenizer}
Each canonical view j is independently encoded by a shared ViT,
producing $S$ visual features, which are linearly projected
to dimension $D$ if necessary, yielding
$F_j\in\mathbb{R}^{S\times D}$.
To incorporate camera geometry, we associate each patch with
a Pl\"ucker ray,
comprising its viewing direction and moment (the cross product
of the camera center and ray direction), both expressed in the
ego-vehicle coordinate frame. These rays encode the camera
position and orientation, allowing the tokenizer to interpret
visual features according to their spatial configuration.

A learnable MLP maps the ray coordinates to the visual feature dimension. The output positional embedding $P_j$ is added to the visual features:
{
\begin{equation*}
    X_j=F_j+P_j\in\mathbb{R}^{S\times D} \> .\label{eq:ray_conditioned_features}
\end{equation*}
}
A shared bank of $L$ learnable queries $Q\in\mathbb{R}^{L\times D}$ then compresses each view into a fixed set of tokens through a single head cross-attention block: 
{
\begin{equation*}
    Z_j=\operatorname{FFN}\!\left(
       \operatorname{CrossAttn}(Q,X_j)\right)
    \in\mathbb{R}^{L\times D} \> .
    \label{eq:per_view_tokens}
\end{equation*}
%
}

Because the same queries are used for every view, corresponding token indices can be aggregated across cameras. We obtain the final scene representation by max pooling: 
{
\begin{equation*}
    Z=\max_jZ_j \; \in\mathbb{R}^{L\times D} \> .
    \label{eq:view_pooling}
\end{equation*}
}
This permutation-invariant operation accommodates varying numbers of physical and virtual cameras while keeping the output token budget fixed. In particular, adding virtual views does not require modifying the tokenizer or its downstream interface.

\subsection{Geometry-aware pretraining}
\label{sec:pretraining}

Our latent representation has no explicit BEV grid, but we use BEV feature prediction as a pretext task to associate image content with its spatial location. As shown in \autoref{fig:pretraining}, a lightweight decoder predicts, from the scene tokens, BEV targets built from a frozen image teacher and LiDAR points. LiDAR serves only as pretraining supervision, so the tokenizer remains camera-only.

\myparagraph{LiDAR-grounded BEV targets.}
Let $F_T\in\mathbb{R}^{S\times D_T}$ be visual features extracted by a frozen ViT teacher from a virtual view, with dimension $D_T$.
We project the LiDAR points onto the image and assign
each valid point the normalized teacher feature in $F_T$ of its corresponding
patch.
We then construct the target BEV features by projecting the points in BEV plane. The point features are averaged and then normalized within each occupied BEV cell.
We denote the resulting target feature for cell $b$
as $\mathbf{f}_{b}\in\mathbb{R}^{D_T}$, and the set of occupied cells as $\mathcal{B}$.

\myparagraph{BEV feature prediction.}
For each occupied cell $b$ with BEV center $\mathbf{x}_b\in\mathbb{R}^2$, a coordinate MLP produces the query $\mathbf{q}_b=h_{\mathrm{pos}}(\mathbf{x}_b)$. The pretraining decoder uses cross-attention to read the scene tokens $Z$, with learnable token-position embeddings $E\in\mathbb{R}^{L\times D}$, followed by a feed-forward network and a projection to the teacher feature dimension:
$
    \widehat{\mathbf{f}}_b
    =W_{\mathrm{out}}\,\operatorname{FFN}\!\left(
       \operatorname{Attn}(\mathbf{q}_b,E,Z)\right)
    \in\mathbb{R}^{D_T} \> .
    \label{eq:bev_decoder}
$

We train the student tokenizer and BEV decoder $\Pi$ by minimizing the L2 distance between the normalized predicted and target features over occupied BEV cells.
{
\begin{equation}
    \mathcal{L}_{\mathrm{BEV}} = \frac{1}{|\mathcal{B}|}\sum_{b\in\mathcal{B}} \| \widehat{\mathbf{f}}_{b}-\mathbf{f}_{b}\|_2^2 \> .
    \label{eq:bev_loss}
\end{equation}
}

No supervision is imposed on empty BEV cells. Importantly, the decoder is used to impose spatial supervision during pretraining; it is not part of the scene tokenizer.

\myparagraph{Camera-pose augmentation.}
Training on a fixed camera rig may lead the tokenizer to
memorize the mapping between image regions and BEV locations,
rather than learning to interpret camera poses.
To prevent this, we augment camera poses in the ego frame
through random yaw rotations $R_z(\alpha)$, with $\alpha$
sampled over $360^\circ$, and horizontal translations
$\boldsymbol{\delta}=[\delta_x,\delta_y,0]^\top$.
The augmented pose of each virtual camera is given by
{\small $\widetilde{R}_j' = R_z(\alpha)\,\widetilde{R}_j$} and {\small $\widetilde{\mathbf{t}}_j' = R_z(\alpha)\,\widetilde{\mathbf{t}}_j + \boldsymbol{\delta}$}.

We apply the same transformation to the LiDAR points,
updating their BEV locations, and compute the Pl\"ucker
rays from the augmented camera poses.
Since the cameras and LiDAR points undergo the same
transformation, their relative geometry remains unchanged,
allowing us to preserve the original images.
However, the corresponding BEV targets shift according
to the augmentation. The tokenizer must therefore learn
to associate visual features with their spatial locations
using the camera poses, rather than relying on fixed
image-to-BEV correspondences.

Planar transformations do not reproduce changes in mounting height. We therefore complement them with vertical camera translations synthesized by a lightweight pretrained novel-view model~\cite{rahary2026one}. For such augmented images, we update the camera pose and reproject LiDAR points into the synthesized view. Together, these augmentations provide pose diversity without requiring recordings from multiple physical camera rigs.

\input{fig/pretraining}
\myparagraph{View sampling and pooling during pretraining.}
For efficiency, most pretraining steps process a single virtual view, sampled at a random orientation within the source camera's field of view. Because downstream inference aggregates tokens from multiple views, we also train with the pooling operation. In a subset of iterations, we encode a second view from a different scene and max-pool its tokens with those of the primary view. Writing $Z_a$ and $Z_b$ for the two token sets, the decoder input is
{
\begin{equation*}
    \overline Z=
    \begin{cases}
      Z_a, & \text{single-view step} \> ,\\
      \max(Z_a,Z_b), & \text{mixed-view step} \> ,
    \end{cases}
    \label{eq:pretraining_pooling}
\end{equation*}
}
where the maximum is element-wise. In both cases, the BEV targets and the loss in \cref{eq:bev_loss} are defined by the primary scene $a$. Thus, pretraining exposes the encoder to the same token aggregation used for variable-view inference, without requiring full-rig processing in every iteration.

\subsection{Downstream fine-tuning}
\label{sec:finetuning}
After pretraining, we adapt the scene tokenizer to 3D object detection, BEV vehicle segmentation, and end-to-end trajectory planning. All tasks share the same tokenizer architecture, while the latent feature dimension and task-specific heads are adapted to their respective requirements.  
For perception tasks, we reuse the pretrained token-to-BEV decoder $\Pi$ to obtain spatial features for detection and segmentation.
For end-to-end planning, the planning head directly processes the latent scene tokens:
\begin{equation*}
\resizebox{\columnwidth}{!}{$
    \widehat{\mathbf{y}}_{\mathrm{det}} = h_{\mathrm{det}}(\Pi(Z)), \quad
    \widehat{\mathbf{y}}_{\mathrm{seg}} = h_{\mathrm{seg}}(\Pi(Z)), \quad
    \widehat{\mathbf{y}}_{\mathrm{plan}} = h_{\mathrm{plan}}(Z).
$}
\end{equation*}
The task-specific models are optimized using their respective supervision and losses, $\mathcal{L}_{\mathrm{task}}(\widehat{\mathbf{y}},\mathbf{y})$. The BEV projection is attached only when required by the downstream head. Unlike explicit image-to-BEV lifting or projection, it reads an already learned set of scene tokens. 

\section{Experiments}
\label{sec:exp}

\subsection{Experimental setup}
\label{sec:exp:setup}

\myparagraph{Method.} Across all tasks, we use our scene tokenizer as the representation backbone, paired with a task-specific decoder or a prediction head. When the downstream architecture requires BEV features, we additionally use the BEV decoder from pretraining. We follow standard evaluation protocols and, whenever possible, evaluate existing methods' checkpoints in the cross-rig generalization setting. Per-task implementation details and baseline descriptions are provided in the supplementary materials.

\myparagraph{Tasks and metrics.}
We evaluate our approach on perception tasks (BEV vehicle segmentation, 3D object detection) and planning. Each model is trained on one dataset and evaluated in zero-shot on other camera rigs. We take advantage of rig variety across datasets to evaluate on unseen rigs.
BEV vehicle segmentation is evaluated with Intersection over Union (IoU) metric with an occupancy probability threshold of $0.5$, 3D object detection with mean Average-Precision (mAP). Planning is evaluated in open-loop in generalization with EPDMS, and PDMS in domain. It is also evaluated in closed-loop with a simulator score. Those driving scores are designed to aggregate infraction penalties and quality scores like comfort or progress instead of measuring a similarity to an expert driving trajectory.

\myparagraph{Datasets.} 
The datasets used during evaluations include synthetic datasets collected on CARLA~\cite{Dosovitskiy17carla} and real datasets such as nuPlan~\cite{caesar2021nuplan}, nuScenes~\cite{nuscenes}, Waymo Open Dataset (WOD)~\cite{waymo}, Argoverse 2 (AV2)~\cite{wilson2021argoverse}, KITTI-360~\cite{kitti360}, PandaSet~\cite{pandaset} and PhysicalAI autonomous vehicle NCore~\cite{nvidia2026paiavncore}. The synthetic data from CARLA~\cite{Dosovitskiy17carla} is acquired by PCCR~\cite{bader2026Understanding} with 14 different camera rigs in identical scenarios. It therefore disentangles the rig effect from any other domain gap. 
For the closed-loop evaluation of planning, the agent evolves in the photorealistic environment of AlpaSim~\cite{alpasim_2025} (nuPlan track) reconstructed from the nuPlan images.

\myparagraph{\method{} implementation details.}
The ViT teacher used for pretraining throughout the experiments is a DINOv2-Large~\cite{oquab2024dinov2} frozen. We match the focal length to that of the baselines and use an image resolution of $224\times 448$, reduced by a factor of two for BEV segmentation. The field of view is determined by the chosen focal length and image resolution. During pretraining, the BEV target is a $256 \times 256$ grid of $0.5$\,m cells. The tokens of two tiles are max-pooled in $40\%$ of the steps, the horizontal shift is drawn within $2$\,m, and the vertical move within $\pm 1$\,m with probability $0.5$. The lightweight novel view synthesis model used online in pretraining is OVIE~\cite{rahary2026one}. The vertical novel view augmentations are done in resolution $512\times512$ and the tile is center-cropped to the target resolution. For perception tasks, we reuse the pretrained BEV decoder and finetune it. We also keep the pose augmentations during finetuning stage. However, for planning, the augmentations are only done during the pretraining stage.
For perception tasks, we study the effect of scaling by scaling the ViT backbone of \method{}, producing three flavors, \method-S, \method-B and \method-L, which use a DINOv2 ViT-S, ViT-B and ViT-L backbone.
Complete and detailed implementation details for reproduction are provided in supplementary materials.

\subsection{BEV segmentation} \label{sec:segmentation}
\begin{table}[t]
\caption{\textbf{BEV vehicle segmentation.}
Vehicle IoU@0.5 on the nuScenes validation set, and zero-shot on AV2, KITTI-360, nuPlan-mini, WOD, PandaSet, and NCore.
$^\dagger$Designed for generalization across camera setups.
$^*$Models retrained at the same resolution and without visibility filtering to ensure a consistent evaluation setup.
Avg: mean over the out-of-distribution datasets.
}
\label{tab:seg_nuscenes}
\vspace{-2mm}
\centering
\scriptsize
\setlength{\tabcolsep}{2.5pt}
\newlength{\segcolw}\settowidth{\segcolw}{nuPlan}
\resizebox{\linewidth}{!}{%
\begin{tabular}{l|>{\columncolor{black!15}}w{c}{\segcolw}|>{\columncolor{green!15}}w{c}{\segcolw}|*{3}{w{c}{\segcolw}}|*{3}{w{c}{\segcolw}}}
\multicolumn{7}{l}{a) Benchmark comparison, comparable backbone sizes}\\
\toprule
    & \multicolumn{8}{c}{Vehicle IoU@0.5 ($\uparrow$), no visibility filtering} \\
    & In dist. & \multicolumn{7}{c}{Out of dist.} \\
 & nu- & &  & KITTI- & nuPlan &  & Panda- & \\
Method & Scenes & Avg & AV2 & 360 & mini & WOD & Set & NCore\\
\midrule
\multicolumn{9}{l}{\textit{Depth-based lifting}} \\
FIERY static~\cite{hu2021fiery} & 35.2$^*$ & 13.5 & 26.9 & 1.8 & 29.5 & 7.8 & 7.0 & 8.1\\ 
GaussianLSS~\cite{Lu_2025_CVPR} &38.3\phantom{$^*$} & 12.9 & 27.6 & 2.2 & 29.3 & 6.0 & 5.0 & 7.5\\ 
UniDrive$^\dagger$~\cite{li2025UniDrive} & 34.0$^*$ & 22.2 & 27.3 & 31.7 & 28.5 & 13.9 & 17.5 & 14.2\\ 
CoIn3D$^\dagger$~\cite{kuang2026CoIn3D} & 34.7$^*$ & 25.2 & 30.4 & 21.3 & 33.1 & 27.1 & \underline{21.9} & 17.1\\
\midrule
\multicolumn{9}{l}{\textit{Geometric projection}} \\
BEVFormer~\cite{li2022BEVFormer} & 36.4$^*$ & 16.9 & 20.9 & 2.4 & 31.1 & 15.3 & 17.4 & 14.4\\ 
Simple-BEV~\cite{harley2023simple} & 36.8$^*$ & 21.7 & 28.6 & 19.2 & 27.7 & 18.1 & 17.8 & \underline{18.9}\\
PointBeV~\cite{chambon2024pointbev} & \underline{38.7}\phantom{$^*$} & \underline{27.4} & \underline{31.0} & \underline{32.1} & \underline{33.7} & \underline{30.1} & 21.3 & 16.3\\ 
\midrule
\multicolumn{9}{l}{\textit{Global cross-attention}} \\
CVT~\cite{zhou2022cross} & 23.6$^*$ & 9.0 & 16.2 & 3.3 & 17.0 & 7.5 & 6.1 & 4.0\\  
LaRa~\cite{bartoccioni2023lara} & 34.4$^*$ & 12.0 & 21.6 & 3.4 & 21.9 & 7.6 & 11.4 & 5.9\\ 
\rowcolor{blue!15}
\method-S & \cellcolor{black!15} \bf 39.9\phantom{$^*$} & \cellcolor{green!15} \bf 33.3 & \bf 35.9 & \bf 39.0 & \bf 36.3 & \bf 31.4 & \bf 30.2 & \bf 27.2\\ 
\bottomrule
\multicolumn{1}{l}{~}\\
\multicolumn{7}{l}{b) scaling the tokenizer}\\
\toprule
\rowcolor{blue!15}
\method-B & \cellcolor{black!15} 41.8\phantom{$^*$} & \cellcolor{green!15} 34.3 &  37.0 &  40.1 & 37.1 & 32.9 & 30.8 & 28.1\\ 
\rowcolor{blue!15}
\method-L & \cellcolor{black!15} \bf 43.6\phantom{$^*$} & \cellcolor{green!15} \bf 35.8 & \bf 38.7 & \bf 40.4 & \bf 38.4 & \bf 34.6 & \bf 32.7 & \bf 30.1\\ 
\bottomrule
\end{tabular}%
}
\end{table}

\begin{table*}[t]

\caption{\textbf{3D object detection on PCCR.}
mAP of models trained on Rig 1 and evaluated on the test set of each of the 14 PCCR rigs~\cite{bader2026Understanding}.
Avg is over the 13 out-of-distribution rigs.
}
\vspace{-2mm}
\label{tab:tiling_pccr}
\centering
\scriptsize
\setlength{\tabcolsep}{2.5pt}
\newlength{\rigcolw}\settowidth{\rigcolw}{6 cam.}%
\settowidth{\dimen0}{Transl.}\ifdim\dimen0>\rigcolw\setlength{\rigcolw}{\dimen0}\fi
\settowidth{\dimen0}{\textbf{00.00}}\ifdim\dimen0>\rigcolw\setlength{\rigcolw}{\dimen0}\fi
{%
\begin{tabular}{ll|>{\columncolor{black!15}}w{c}{\rigcolw}|>{\columncolor{green!15}}w{c}{\rigcolw}|*{5}{w{c}{\rigcolw}}|*{8}{w{c}{\rigcolw}}}
\multicolumn{4}{l}{a) Benchmark comparison, comparable backbone sizes} & \multicolumn{12}{c}{3D detection mAP ($\uparrow$), trained on Rig 1}\\
\toprule
 & & In dist. & \multicolumn{14}{c}{Out of distribution} \\
 && & \multicolumn{1}{c|}{} & \multicolumn{5}{c|}{One factor of Rig 1 varied} & \multicolumn{8}{c}{Other vehicles} \\

&Method & Rig 1 & Avg & 6 cam. & 10 cam. & Focal & Rot. & Transl. & Rig 2 & Rig 3 & Rig 4 & Rig 5 & Rig 6 & Rig 7 & Rig 8 & Rig 9 \\
\midrule
&BEVDet~\cite{huang2021bevdet} & 23.8 &  12.3 & 21.5 & 27.1 & 0.5 & 25.5 & 21.1 & 1.0 & 8.6 & 24.6 & 0.0 & 7.5 & 11.5 & 6.0 & 4.9\\
\textit{Depth-based}&BEVFusion~\cite{liu2023bevfusion} & 20.6 &  10.6 & 19.0 & 21.3 & 0.7 & 18.9 & 17.2 & 1.8 & 12.1 & 20.4 & 0.0 & 8.6 & 10.2 & 2.8 & 5.3\\
\textit{lifting}&UniDrive~\cite{li2025UniDrive} & 13.5 &  8.1 & 11.7 & 14.1 & 9.4 & 7.4 & 12.6 & 8.6 & 8.7 & 13.1 & 4.5 & 1.2 & 7.7 & 5.6 & 0.5\\
&CoIn3D~\cite{kuang2026CoIn3D} & \textbf{25.2} &  18.5 & 22.8 & \textbf{28.8} & 18.3 & \textbf{27.3} & \textbf{30.1} & 12.1 & \textbf{23.7} & \textbf{25.8} & 0.0 & 15.2 & 18.4 & 9.4 & 8.3\\
\midrule
\textit{Geometric}&Fast-BEV~\cite{li2024fast} & 10.0 &  6.4 & 9.7 & 14.9 & 4.7 & 13.7 & 14.3 & 5.4 & 7.0 & 4.8 & 0.9 & 0.0 & 7.0 & 1.4 & 0.0\\
\textit{projection}&BEVFormer~\cite{li2022BEVFormer} & 19.6 &  12.2 & 17.8 & 22.4 & 11.3 & 21.2 & 18.1 & 9.8 & 13.4 & 19.6 & 1.0 & 5.7 & 8.6 & 7.1 & 2.5\\
\midrule
\textit{Monocular,}&MonoIA~\cite{zhang2026monoia} & 13.4 &  9.9 & 12.8 & 14.6 & 11.0 & 15.1 & 13.0 & 8.9 & 12.1 & 13.2 & 0.8 & 7.2 & 9.6 & 6.1 & 4.5\\
\textit{per camera}&CHARM3R~\cite{kumar2025charm3r} & 21.9 &  15.1 & 15.7 & 25.0 & 17.4 & 25.4 & 21.3 & 15.3 & 17.6 & 23.0 & 1.5 & 8.3 & 14.0 & 7.7 & 3.7\\
\midrule
\textit{Global} &PETR~\cite{liu2022petr} & 16.5 &  6.6 & 14.6 & 16.4 & 1.8 & 14.2 & 10.4 & 1.4 & 8.3 & 13.3 & 0.1 & 0.0 & 4.5 & 1.4 & 0.0\\
\rowcolor{blue!15}
\cellcolor{white}\textit{cross-attention}&\method-S & \cellcolor{black!15} 25.1 & \cellcolor{green!15} \bf 20.4 & \textbf{23.9} & 28.0 & \textbf{22.9} & 22.5 & 24.9 & \textbf{17.4} & 22.1 & 25.3 & \textbf{13.6} & \textbf{17.0} & \textbf{19.5} & \textbf{16.3} & \textbf{11.6}\\
\bottomrule
\multicolumn{2}{l}{~}\\[-1ex]
\multicolumn{8}{l}{b) scaling the tokenizer}\\
\toprule

\rowcolor{blue!15}
\cellcolor{white}&\method-B & \cellcolor{black!15} 28.1 & \cellcolor{green!15} 24.3 & 26.7 & 30.5 & 26.4 & 27.2 & 27.8 & 21.4 & 25.6 & 28.4 & 17.2 & 22.5 & 23.7 & 20.7 & 17.4\\
\rowcolor{blue!15}
\cellcolor{white}&\method-L & \cellcolor{black!15} \bf 31.9 & \cellcolor{green!15} \bf 28.0 & \bf 30.7 & \bf 34.0 & \bf 29.8 & \bf 31.0 & \bf 32.7 & \bf 25.7 & \bf 29.0 & \bf 32.1 & \bf 21.4 & \bf 25.3 & \bf 28.1 & \bf 24.6 & \bf 20.0\\
\bottomrule
\end{tabular}%
}
\vspace{-1mm}
\end{table*}

We study BEV vehicle segmentation in \autoref{tab:seg_nuscenes}.

\myparagraph{Architecture.}

We produce a BEV map using the same mechanism as in pretraining, i.e., BEV queries cross-attend to the 2048 latent scene tokens $Z$.
Then we use the same BEV decoder as in LaRa~\cite{bartoccioni2023lara}.
\method{} is pretrained and finetuned on the in-distribution dataset, nuScenes.
For finetuning loss, we follow PointBeV~\cite{chambon2024pointbev}.
Each training sample draws randomly 4 tiles in 4 cameras to keep memory low, and the test reads every tile of the rig.

\myparagraph{In-domain results.}
\method-S is comparable in size to the EfficientNet-B4, Swin-T or ResNet-50 used by prior works.
Our approach reaches state-of-the-art performance on vehicle segmentation in the BEV space among reproducible methods, 1.2 points above PointBeV~\cite{chambon2024pointbev}.
In particular, the compression to scene tokens before BEV up-lifting does not appear to be a bottleneck for the task.

\myparagraph{Generalization results.}
Beyond strong in-distribution performance, \method{} sets a new out-of-distribution state of the art, with 33.3 IoU on average against 27.4 for the best baseline, PointBeV~\cite{chambon2024pointbev}. All baselines degrade under rig shifts, including those designed for robustness. Depth-based lifting methods~\cite{Lu_2025_CVPR,hu2021fiery} collapse when focal lengths differ from training: FIERY~\cite{hu2021fiery} and GaussianLSS~\cite{Lu_2025_CVPR} fall to about 2 IoU on KITTI-360, whose cameras sit at nuScenes heights but have a much wider field of view. Global cross-attention methods~\cite{bartoccioni2023lara,zhou2022cross} fail similarly, because their implicit depth depends on the source focal length. 
Our canonical virtual cameras resolve this train–test focal length discrepancy, which lead to reliable perception across camera rigs.

\myparagraph{Scaling \method.}
\method{} scales with its ViT backbone. Moving from ViT-S to ViT-L adds 3.7 IoU on nuScenes and 2.5 on average out of distribution, and every dataset improves at each step from ViT-S to ViT-B to ViT-L.

\subsection{3D object detection}

We study 3D object detection in \autoref{tab:tiling_pccr}.

\myparagraph{Architecture.} 

As for BEV segmentation, we create a BEV feature map by initializing learnable queries that cross-attend to the $2048$ scene tokens $Z$.
We use the BEVDet~\cite{huang2021bevdet} decoder: convolutional neck and CenterPoint head~\cite{yin2021centerpoint}.
The model is pretrained and finetuned on the Rig 1 training frames of PCCR, like every baseline.

\vspace{-1mm}
\myparagraph{In-domain results.}
Using \method{} as a backbone for 3D detection shows on-par results
with respect to the best performing method CoIn3D on PCCR~\cite{bader2026Understanding}.
Following the segmentation conclusions, our tokenizer produces a scene representation suitable for object localization and recognition.

\myparagraph{Generalization results.}
PCCR provides fourteen rigs.
Five of them are variations of a single factor of Rig 1. On the focal-length rig, \method{} leads clearly, since its virtual cameras keep test-time intrinsics identical to training. Focal augmentation method CoIn3D~\cite{kuang2026CoIn3D} degrades more.
BEVDet~\cite{huang2021bevdet}, BEVFusion~\cite{liu2023bevfusion} and PETR~\cite{liu2022petr} collapse, as the focal change rescales their depth estimates. 
On the rotation and translation rigs, methods using test-time calibration outperform global cross-attention methods that must learn the image-to-3D mapping. 
\method{} stays within 3 points of Rig 1, thanks to reference-frame augmentations and vertical novel views that, unlike CoIn3D’s per-scene Gaussian reconstruction, are cheap to apply at scale. 
On the camera-count rigs, pooling per-camera latent tokens makes \method{} robust to the number of input images.
\method{} achieves the highest mean out-of-distribution mAP, reaching 28.0 with ViT-L. The supplementary materials repeats this comparison on a subset of baselines with each PCCR rig as the training rig.

\subsection{End-to-end driving}

\myparagraph{Architectures.}

We pretrain \method-S on nuPlan.
For end-to-end driving, we use the DrivoR~\cite{kirby2026Driving} decoder directly on $256$ scene tokens $Z$.
We follow the training procedure of ~\cite{kirby2026Driving} and finetune our tokenizer with LoRA~\cite{hu2022lora} on NAVSIM~\cite{dauner2024navsim}.
Additionally, we experiment with GTRS-Dense~\cite{li2025gtrs} decoder in their training recipe.

\myparagraph{Open-loop in-domain results.}
In open-loop evaluation (\autoref{tab:benchmark_navsim_v1_small}), \method{} outperforms DrivoR~\cite{kirby2026Driving}, with the same decoder and training setup, and RAP-DINO despite using ten times less training data.

\myparagraph{Open-loop generalization results.}

Out of distribution, \method{} raises mean EPDMS from 71.3 to 83.2 over DrivoR, which shares its decoder and training recipe. The largest gain occurs on WOD, whose cameras differ in focal length and height, where EPDMS goes from 60.0 to 82.4. \method{} scores best on every dataset.

\ifdefined\navw\else\newlength{\navw}\fi
\begin{table}[t]
    \caption{\textbf{Driving.} PDMS on navtest (in distribution) and EPDMS on the nav123d~\cite{dauner2026123D,dauner2024navsim} splits of WOD, Argoverse~2 and nuScenes (out of distribution). Avg: mean of the out-of-distribution datasets. }
    \vspace{-2mm}
    \label{tab:benchmark_navsim_v1_small}

    \centering
    \scriptsize
    \setlength{\tabcolsep}{1.8pt}
    \settowidth{\navw}{NAVSIM}
    {
        \begin{tabular}{@{}l@{}r|>{\columncolor{black!15}}w{c}{\navw}|>{\columncolor{green!15}}w{c}{\navw}|*{3}{w{c}{\navw}}}
            \toprule
                   & & In dist. & \multicolumn{4}{c}{Out-of-dist.}\\
            Method & & PDMS & \multicolumn{4}{c}{nav123d\cite{dauner2026123D,dauner2024navsim} EPDMS}\\
                   & & NAVSIM &  Avg & WOD & AV2 & nuSc. \\
            \midrule
            \rowcolor{black!15}
            \multicolumn{7}{@{}l}{\textit{Reference methods}} \\
            \rowcolor{black!15}
            Human driver& \cite{dauner2024navsim}            & 94.8 & 92.9 & 93.5 & 92.3 & 92.8 \\ 
            \rowcolor{black!15}
            PDM‑Closed & \cite{dauner2023pdm}              &  89.1 & 92.9 & 95.4 & 87.7 & 95.6 \\
            \midrule        
            Constant velocity && & 19.6 & 17.3 & 24.4 & 17.0 \\
            Ego‑stat. MLP & \cite{dauner2024navsim}      &  65.6 & 54.5 & 52.9 & 58.7 & 52.0 \\
            AutoVLA & \cite{zhou2025autovla}                & 89.1 & 57.5 & 57.3 & 52.3 & 62.9 \\
            Latent-WAM & \cite{wang2026latentwam} & 88.8 & 67.8 & 58.6 & 64.5 & 80.2 \\
            LTF & \cite{chitta2022transfuser} &  83.8 & 68.7 & 64.1 & 67.3 & 74.7 \\
            GTRS-D \tiny{(V2-99)} & \cite{li2025gtrs} & 91.0 & 70.0 & 51.8 & 75.4 & 82.7 \\
            ReCogDrive & \cite{xiong2026recogdrive} &  90.8 & 70.2 & 62.5 & 69.1 & 78.9 \\
            RAP-DINO & \cite{feng2026RAP} & 93.8 & 70.6 & 70.0 & 57.0 & 84.7 \\
            DrivoR  &\cite{kirby2026Driving} &  93.7 & 71.3 & 60.0 & 73.7 & 80.3 \\
            DriveSuprim \tiny{(ViT-L)} & \cite{yao2026drivesuprim}         & 93.5 & 72.0 & 57.5 & 73.9 & 84.5 \\
            DiffusionDrive & \cite{liao2025diffusiondrive} & 88.1 & 74.4 & 75.6 & 71.4 & 76.1 \\
            SparseDriveV2 &\cite{sun2026sparsedrivev2}& 92.2 & 77.4 & 70.7 & 77.7 & 83.9 \\
            VR-Drive & \cite{cho2025VRDrive} & 92.3 & 79.3 & 75.8 & 77.1 & 85.0 \\
            \rowcolor{blue!15}
            \multicolumn{2}{l|}{\method-S}& \cellcolor{black!15} \bf 94.1 & \cellcolor{green!15} \bf 83.2 & \bf 82.4 & \bf 79.6 & \bf 87.6 \\
            \bottomrule
        \end{tabular}
    }
\end{table}

\myparagraph{Closed-loop results.}

In closed loop on AlpaSim’s photorealistic nuPlan track (\cref{fig:alpasim_spider}), replacing the original perception with \method{} raises the mean score over 17 rigs from 72.3 to 81.3 for GTRS-D and from 78.5 to 84.3 for DrivoR, so the gains are not tied to a specific decoder.  The gains come from the rigs that differ most from nuPlan. DrivoR drops to 57.9 on Rig 2, which has no central front camera, and to 68.2 on KITTI-360 rig, whose front camera has low focal and side cameras look sideways, whereas DrivoR with \method{} stays within 78.3–87.3 on every rig. VR-Drive~\cite{cho2025VRDrive} averages 80.8, below \method{}.
\cref{fig:qualitative_planning} shows a successful rollout by our method where others fail. The supplementary material provides further qualitative results across all tasks, along with camera input and scoring details.

\definecolor{spBase}{HTML}{8C8B86}
\definecolor{spOurs}{HTML}{1C5CAB}
\definecolor{spGrid}{HTML}{CBD5E1}
\newcommand{\spiderR}{1.14}
\newcommand{\spiderStart}{42.353}
\newcommand{\spiderLabels}{nuPlan,nuScenes,PandaSet,KITTI-360,WOD,R1,R1-f,R1-r,R1-t,R2,R3,R4,R5,R6,R7,R8,R9}
\newcommand{\spiderPoly}[2]{%
  \def\spPath{}%
  \foreach \v [count=\i from 0] in {#2} {%
    \pgfmathsetmacro{\a}{\spiderStart-\i*360/17}%
    \pgfmathsetmacro{\r}{(\v-40)/50*\spiderR}%
    \coordinate (sp-\i) at (\a:\r);%
  }%
  \fill[#1, opacity=0.10] (sp-0) \foreach \i in {1,...,16} {-- (sp-\i)} -- cycle;%
  \draw[#1, line width=0.9pt, line join=round] (sp-0) \foreach \i in {1,...,16} {-- (sp-\i)} -- cycle;%
  \foreach \i in {0,...,16} {\fill[#1] (sp-\i) circle (0.85pt);}%
}
\newcommand{\spiderMean}[1]{%
  \gdef\spSum{0}%
  \foreach \v in {#1} {\pgfmathparse{\spSum+\v}\xdef\spSum{\pgfmathresult}}%
  \pgfmathsetmacro{\spM}{\spSum/17}%
}
\newcommand{\spiderPanel}[3]{%
  \begin{tikzpicture}[font=\fontsize{6.5}{7.5}\selectfont]
    \foreach \s in {50,60,70,80,90} {%
      \pgfmathsetmacro{\r}{(\s-40)/50*\spiderR}%
      \draw[spGrid, line width=0.3pt] (0,0) circle (\r);%
    }
    \foreach \l [count=\i from 0] in \spiderLabels {%
      \pgfmathsetmacro{\a}{\spiderStart-\i*360/17}%
      \draw[spGrid, line width=0.3pt] (0,0) -- (\a:\spiderR);%
      \pgfmathsetmacro{\dx}{(\i==6)*0.02 - (\i==7)*0.12}
      \pgfmathsetmacro{\anc}{cos(\a) > 0.6 ? 180 : (cos(\a) < -0.6 ? 0 : \a+180)}%
      \node[anchor=\anc, inner sep=1.2pt, text=tkInk, xshift=\dx cm] at (\a:\spiderR+0.08) {\l};%
    }
    \spiderPoly{spBase}{#2}
    \spiderPoly{spOurs}{#3}
    \foreach \s in {50,70,90} {%
      \pgfmathsetmacro{\r}{(\s-40)/50*\spiderR}%
      \node[text=tkLine, font=\fontsize{5.5}{6}\selectfont, inner sep=0.5pt, fill=white, fill opacity=0.8, text opacity=1] at (\spiderStart-11.5*360/17:\r) {\s};
    }
    \node[font=\footnotesize\bfseries, text=tkInk] at (0,\spiderR+0.5) {#1};
    \spiderMean{#2}\let\spMb\spM \spiderMean{#3}%
    \node[font=\footnotesize, text=tkInk] at (0,-\spiderR-0.58)
      {mean \textcolor{spBase}{\textbf{\pgfmathprintnumber[fixed,fixed zerofill,precision=1]{\spMb}}} $\rightarrow$
            \textcolor{spOurs}{\textbf{\pgfmathprintnumber[fixed,fixed zerofill,precision=1]{\spM}}}};
  \end{tikzpicture}%
}
\begin{figure}[t]
  \centering
  \spiderPanel{GTRS-D decoder}%
    {81.3,80.3,72.5,79.9,70.4,74.3,75.8,75.0,78.7,54.3,85.7,74.6,60.0,69.2,71.9,56.9,69.0}%
    {85.0,84.6,82.6,82.4,81.2,80.6,78.8,80.7,81.5,76.2,82.2,80.2,81.9,79.8,82.5,81.8,80.4}%
  \hfill
  \spiderPanel{DrivoR decoder}%
    {88.3,89.3,85.8,68.2,84.8,80.1,69.5,79.8,84.6,57.9,82.5,79.6,75.2,79.7,73.3,75.0,80.2}%
    {86.5,87.3,87.1,86.7,86.9,80.5,81.0,78.3,82.5,80.1,86.0,80.0,85.9,86.7,83.8,86.0,87.0}%
  \\[2pt]
  {\footnotesize
  \tikz[baseline=-0.6ex]{\draw[spBase, line width=0.9pt] (0,0) -- (0.4,0); \fill[spBase] (0.2,0) circle (0.85pt);}~Original perception
  \quad
  \tikz[baseline=-0.6ex]{\draw[spOurs, line width=0.9pt] (0,0) -- (0.4,0); \fill[spOurs] (0.2,0) circle (0.85pt);}~ \method}
  \caption{\textbf{Closed-loop scores on AlpaSim's nuPlan track per camera rig.}
    Scene score of GTRS-D (left) and DrivoR (right) with their original perception and with \method{}.
    Below each plot, the mean score over the 17 rigs.
    }
  \label{fig:alpasim_spider}
\end{figure}

\begin{figure}[t]
  \centering
  \includegraphics[width=\columnwidth]{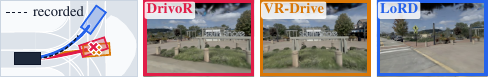}
  \caption{
    \textbf{Closed-loop rollouts through a left turn with the KITTI-360 rig.}
Left: top-down view showing the initial ego position (black), recorded trajectory, and model trajectories matching the image-border colors.
Right: front-camera views at failure for DrivoR and VR-Drive, and at successful completion for \method{}.
    }
  \label{fig:qualitative_planning}
\end{figure}

\subsection{Ablations}
We detail the ablations reported in \autoref{tab:ablations}, conducted on the BEV vehicle segmentation task following the same experimental protocol as in \autoref{sec:segmentation}.

\myparagraph{Pretraining.}

This baseline uses a DINOv2-initialized ViT with a randomly initialized scene tokenizer and BEV decoder, and is trained to convergence with pose augmentations. Omitting distillation of LiDAR-lifted teacher features reduces IoU across all rigs, with drops ranging from 6.3 points on WOD to 12.3 on KITTI-360.
Even without pretraining, our model performs better than global cross-attention methods in generalization.

\begin{table}[t]
\centering
\scriptsize
\setlength{\tabcolsep}{2.1pt}
\newlength{\ablcolw}\settowidth{\ablcolw}{nuPlan}
\caption{\textbf{Ablations.}
Vehicle IoU at a threshold of 0.5 for models trained on nuScenes, with the protocol of \cref{tab:seg_nuscenes}.
Each row removes one component from \method-S and keeps the rest of its recipe.
Avg: mean over the out-of-distribution datasets.
}
\vspace{-2mm}
\resizebox{\linewidth}{!}{%
\begin{tabular}{l|>{\columncolor{black!15}}w{c}{\ablcolw}|>{\columncolor{green!15}}w{c}{\ablcolw}|*{3}{w{c}{\ablcolw}}|*{3}{w{c}{\ablcolw}}}
\toprule
    & \multicolumn{8}{c}{Vehicle IoU@0.5 ($\uparrow$), no visibility filtering} \\
    & In dist. & \multicolumn{7}{c}{Out of dist.} \\
 & nu- & &  & KITTI- & nuPlan &  & Panda- & \\
Model & Scenes & Avg & AV2 & 360 & mini & WOD & Set & NCore\\
\midrule
\method & \bf 39.9 & \bf 33.3 & \bf 35.9 & \bf 39.0 & \bf 36.3 & \bf 31.4 & \bf 30.2 & \bf 27.2\\
\midrule
w/o pretraining & 32.7 & 25.5 & 28.4 & 26.7 & 28.8 & 25.1 & 23.6 & 20.6\\
w/o virtual cameras & 36.6 & 16.2 & 23.3 & 5.6 & 30.3 & 15.9 & 11.6 & 10.2\\ 
\quad + focal aug. & 37.2 & 18.9 & 25.6 & 13.8 & 31.0 & 16.3 & 14.2 & 12.2\\
w/ mean pooling & 39.0 & 31.3 & 34.6 & 37.5 & 35.0 & 30.5 & 26.6 & 23.6\\
w/o novel view & 39.3 & 29.6 & 34.5 & 38.4 & 30.6 & 24.3 & 24.6 & 25.2\\
w/o augmentation & 37.5 & 23.0 & 27.8 & 33.4 & 26.4 & 14.4 & 19.4 & 16.7\\ 
\bottomrule
\end{tabular}
}
\label{tab:ablations}
\vspace{-3mm}
\end{table}

\myparagraph{Virtual cameras.}

Removing the virtual-camera step, with the training recipe otherwise unchanged, causes the largest drops on rigs whose focal lengths differ from training. Replacing it with crop-and-resize focal augmentation, as in CoIn3D~\cite{kuang2026CoIn3D} without novel-view synthesis, recovers only part of the gap. Virtual cameras generalize better zero-shot to unseen intrinsics than focal augmentations.

\myparagraph{Augmentations.} 

We disentangle the novel-view synthesis model~\cite{rahary2026one} from the reference-frame augmentations by training two variants: one without vertical novel views, and one without any pose augmentation. 
Removing vertical novel-view augmentation reduces IoU by 5.6-7.1 points on nuPlan, WOD, and PandaSet, whose cameras are mounted higher than nuScenes'. Also removing reference-frame augmentation yields up to a 17.0 point drop on WOD.

\myparagraph{Runtime.} 

Virtual cameras increase the number of images the ViT processes. For four nuPlan cameras, the 36 tiles hold 17\% more patches than the original images but need 45\% fewer operations, since attention is restricted to each tile. 
Processing the full image takes 2\% longer than processing the corresponding canonical virtual-camera tiles.
The supplementary material details the runtime.

\section{Conclusion}
We presented \method{}, a scalable scene tokenizer designed to generalize across unseen camera rigs. By combining canonical virtual cameras with geometry-aware pretraining and camera-pose augmentation, our approach learns spatially grounded representations without relying on explicit geometric bottlenecks within the tokenizer. Extensive experiments on real-world and synthetic datasets demonstrate significant improvements in cross-rig generalization across 3D object detection, BEV vehicle segmentation, and end-to-end trajectory planning. These results highlight the potential of a unified scene representation for transferring perception and driving models across heterogeneous vehicle platforms. Future work will explore robustness to broader \SG{pitch} sensor variations, and temporal scene modeling to further improve generalization in real-world autonomous driving.

\section*{LLM Usage Statement}
We used generative AI tools (Claude and ChatGPT) to implement and debug code, including training and evaluation scripts; to edit parts of the paper for readability; and to create and edit figures.
The authors reviewed all AI-assisted work and take responsibility for the content of this paper.

\section*{Acknowledgment}
We are grateful to Gilles Puy for his valuable contributions to this work during his time at Valeo.ai; he is presently employed by Meta. We acknowledge EuroHPC Joint Undertaking for awarding the project ID EHPC-DEV-2026D07-192 access to Karolina, Czech Republic and the project ID EHPC-AIF-2026FL01-1113 access to Jupiter, Germany.

{
    \small
    \bibliographystyle{ieeenat_fullname}
    \bibliography{ref}
}

\clearpage
\setcounter{page}{1}
\appendix

\twocolumn[{\centering\Large\textbf{Lord of the Rigs: One Tokenizer to Drive Them All}\par\vspace{0.5em}Supplementary Material\par\vspace{1.0em}}]

\makeatletter
\let\apx@addcontentsline\addcontentsline
\def\apx@toc{toc}
\renewcommand{\addcontentsline}[3]{%
  \apx@addcontentsline{#1}{#2}{#3}%
  \def\apx@file{#1}%
  \ifx\apx@file\apx@toc\addtocontents{apx}{\protect\contentsline{#2}{#3}{\thepage}{\@currentHref}}\fi}
\setcounter{tocdepth}{2}
\noindent{\large\bfseries Contents}\par\smallskip
{\small\@starttoc{apx}}
\makeatother
\medskip

\paragraph{Limitations.}
Our geometry-aware pretraining relies on LiDAR to construct spatially grounded supervision. However, LiDAR provides sparse and incomplete coverage of the camera field of view, particularly for distant objects and regions outside its vertical scanning range. Consequently, image regions without corresponding LiDAR observations receive no direct geometric supervision, potentially limiting the spatial understanding learned by the tokenizer.

\myparagraph{Reproducibility.} We provide the necessary details for reproducibility in the main paper and supplementary material. 

\section{Complementary details on datasets, camera rigs and metrics}
\label{sec:suppl_data}

\subsection{Camera rigs}
\label{sec:suppl_rigs}

\cref{tab:rig_intrinsics,tab:pccr_rigs} summarize the camera configurations of the real and synthetic datasets, respectively, with top-down views shown in \cref{fig:rig_topviews}. Beyond camera layouts and focal lengths, the rigs vary in mounting height, ranging from 1.13m for NCore~\cite{nvidia2026paiavncore} to 2.12m for WOD~\cite{waymo}.

\begin{table*}[t]
\centering
\footnotesize
\setlength{\tabcolsep}{4pt}
\caption{\textbf{Camera rigs of the real datasets.}
Cameras sharing the same intrinsics are grouped by row, reporting their count, lens model, native resolution, horizontal and vertical fields of view, and yaw angles ($0^\circ$ forward, positive to the left).
Mounting height is reported as the median across cameras and logs, with the range in parentheses.
$^\dagger$: fields of view account for lens distortion.}
\label{tab:rig_intrinsics}
\begin{tabular}{llcllcccl}
\toprule
Dataset & Cameras & Number & Model & Resolution & HFOV ($^\circ$) & VFOV ($^\circ$) & Yaw ($^\circ$) & Height (m) \\
\midrule
\multirow{2}{*}{nuScenes} & front, sides & 5 & pinhole & $1600 \times 900$ & 65 & 40 & 0, $\pm$56, $\pm$111 & \multirow{2}{*}{1.54 (1.49--1.60)} \\
 & back & 1 & pinhole & $1600 \times 900$ & 90 & 59 & 180 & \\
\midrule
nuPlan & all & 8 & radial & $1920 \times 1080$ & 72$^\dagger$ & 40$^\dagger$ & 0, $\pm$55, $\pm$112, $\pm$141, 180 & 1.87 (1.79--1.98) \\
\midrule
\multirow{2}{*}{WOD} & front, front sides & 3 & radial & $1920 \times 1280$ & 50$^\dagger$ & 34$^\dagger$ & 0, $\pm$45 & \multirow{2}{*}{2.12 (2.11--2.12)} \\
 & sides & 2 & radial & $1920 \times 886$ & 50$^\dagger$ & 24$^\dagger$ & $\pm$90 & \\
\midrule
\multirow{3}{*}{AV2} & ring front & 1 & pinhole & $1550 \times 2048$ & 47 & 60 & 0 & \multirow{3}{*}{1.70 (1.44--1.77)} \\
 & ring others & 6 & pinhole & $2048 \times 1550$ & 63 & 49 & $\pm$45, $\pm$99, $\pm$153 & \\
 & stereo front & 2 & pinhole & $2048 \times 1550$ & 63 & 49 & 0 & \\
\midrule
\multirow{2}{*}{PandaSet} & front (long) & 1 & pinhole & $1920 \times 1080$ & 52 & 31 & 0 & \multirow{2}{*}{2.03 (1.97--2.25)} \\
 & others & 5 & pinhole & $1920 \times 1080$ & 92 & 60 & $\pm$58, $\pm$90, 180 & \\
\midrule
\multirow{2}{*}{KITTI-360} & perspective & 2 & pinhole & $1408 \times 376$ & 104 & 37 & 0 & \multirow{2}{*}{1.55} \\
 & fisheye & 2 & MEI & $1400 \times 1400$ & $\sim$180 & $\sim$180 & $\pm$92 & \\
\midrule
\multirow{3}{*}{NCore} & front, cross & 3 & f-theta & $1920 \times 1080$ & 120 & 67 & 0, $\pm$67 & \multirow{3}{*}{1.13 (0.46--1.65)} \\
 & rear & 2 & f-theta & $1920 \times 1080$ & 70 & 40 & $\pm$152 & \\
 & tele & 2 & f-theta & $1920 \times 1080$ & 30 & 17 & 0, 180 & \\
\bottomrule
\end{tabular}
\end{table*}

\subsection{BEV segmentation}
\label{sec:suppl_seg_eval}

Models are trained on nuScenes~\cite{nuscenes} and evaluated zero-shot on AV2~\cite{wilson2021argoverse}, KITTI-360~\cite{kitti360}, nuPlan-mini~\cite{caesar2021nuplan}, WOD~\cite{waymo}, PandaSet~\cite{pandaset}, and NCore~\cite{nvidia2026paiavncore}, with samples taken every 0.5\,s. We use official held-out splits where available: the validation sets of nuScenes, AV2, and WOD (6,019, 4,806, and 8,069 samples, respectively), and the validation and test logs of nuPlan-mini (15,994 samples). For PandaSet, KITTI-360, and NCore, we use all annotated logs (1,648, 14,225, and 46,980 samples, respectively), as PandaSet and NCore provide no separate splits, while KITTI-360 releases 3D bounding boxes only for its training sequences. All cameras are used except the two fisheye cameras of KITTI-360.

The target includes all vehicle and two-wheeler bounding boxes, consistent with the nuScenes \textit{vehicle} category, without visibility filtering. Boxes are rasterized onto a $200\times200$ BEV grid with 0.5\,m cells, centered at the rear axle. For NCore, where boxes are annotated in the vehicle frame at individual timestamps, we use the vehicle pose interpolated at each box timestamp, following the NCore devkit, rather than the end-of-LiDAR-sweep pose used by py123d~\cite{dauner2026123D}. Finally, for KITTI-360 and WOD, whose cameras lack rear coverage, IoU is computed only over cells within the cameras' horizontal field of view.

\begin{table}[t]
\centering
\footnotesize
\setlength{\tabcolsep}{3pt}
\caption{\textbf{Camera rigs of PCCR.}
For each rig, we report its name, abbreviation, camera count, horizontal fields of view, mounting height range, and ego vehicle type.
All cameras are distortion-free $1280\times720$ pinholes.
The five variants of Rig~1 each modify a single parameter: camera count (6 or 10 instead of 8), focal length, yaw angles, or mounting heights.}
\label{tab:pccr_rigs}
\begin{tabular}{llcccl}
\toprule
Rig & Short & Cams & HFOV ($^\circ$) & Height (m) & Vehicle \\
\midrule
Rig 1 & R1 & 8  & 65            & 0.64--1.40 & SUV \\
6 cam. & R1-c6 & 6  & 65            & 0.64--1.40 & SUV \\
10 cam. & R1-c10 & 10 & 65            & 0.64--1.40 & SUV \\
Focal & R1-f & 8  & 90            & 0.64--1.40 & SUV \\
Rot. & R1-r & 8  & 65            & 0.64--1.40 & SUV \\
Transl. & R1-t & 8  & 65            & 0.90--1.46 & SUV \\
\midrule
Rig 2 & R2 & 6  & 80, 110       & 0.50--1.36 & SUV \\
Rig 3 & R3 & 10 & 75            & 0.50--1.48 & SUV \\
Rig 4 & R4 & 8  & 65            & 0.68--1.04 & sports car \\
Rig 5 & R5 & 4  & 120           & 0.72--1.34 & sports car \\
Rig 6 & R6 & 9  & 75, 120       & 0.86--3.34 & truck \\
Rig 7 & R7 & 7  & 70, 120       & 0.50--1.42 & SUV \\
Rig 8 & R8 & 6  & 65, 100, 120  & 0.60--1.38 & sports car \\
Rig 9 & R9 & 7  & 75, 120       & 1.20--3.34 & truck \\
\bottomrule
\end{tabular}
\end{table}

\subsection{PCCR}
\label{sec:suppl_pccr}

PCCR~\cite{bader2026Understanding} renders identical CARLA~\cite{Dosovitskiy17carla} driving sequences using 14 camera rigs (\cref{tab:pccr_rigs}). All cameras use a $1280\times720$ pinhole model, with rigs varying only in camera count, pose, and focal length. All models, including ours, are pretrained and trained on the 3,780 frames of Rig~1 and evaluated on 1,800 test frames from each rig.

\subsection{Open-loop driving}
\label{sec:suppl_filters}

Planners are trained on 103,288 scenes from the 1,192 OpenScene trainval logs (navtrain and NAVSIM~\cite{dauner2024navsim} validation) and evaluated in-distribution on 12,146 navtest scenes. For zero-shot out-of-distribution evaluation, we use the WOD~\cite{waymo}, AV2~\cite{wilson2021argoverse}, and nuScenes~\cite{nuscenes} validation sets of nav123d~\cite{dauner2026123D}, applying the following filtering protocol.

Each scene contains 3 past frames, the current frame, and 10 future frames at 0.5s intervals, with consecutive scenes sampled every 0.5s. We evaluate both log-replay (LR) and constant-velocity (CV) agents, retaining scenes satisfying
\begin{equation*}
    s_{\textit{LR}} > 0.8
    \quad \text{and} \quad
    s_{\textit{CV}} < 0.8.
\end{equation*}
The first criterion excludes scenes where the recorded trajectory fails the metric, e.g., due to map or annotation errors, while the second removes trivial scenarios that require little planning, such as unobstructed straight driving. As shown in \cref{tab:val_sizes}, this filtering retains 19\%--23\% of scenes. Since WOD lacks logged routes, its evaluation uses inferred routes.

\input{fig/rig_topviews}

\subsection{Closed-loop driving}
\label{sec:suppl_alpasim}

The nuPlan~\cite{caesar2021nuplan} track of AlpaSim~\cite{alpasim_2025} provides MTGS reconstructions of 1,485 navtest~\cite{dauner2024navsim} scenes, evaluated with one closed-loop rollout per scene and replanning every 0.5s. Each scene is rendered using 17 camera rigs with ideal $1920\times1080$ pinhole cameras. Five rigs are adapted from nuPlan, nuScenes~\cite{nuscenes}, PandaSet~\cite{pandaset}, KITTI-360~\cite{kitti360}, and the three front cameras of WOD~\cite{waymo}, aligning their front camera with nuPlan's while preserving the relative poses of the remaining cameras. The other 12 rigs come from PCCR~\cite{bader2026Understanding}: Rigs 1--9 and the focal-length, rotation, and translation variants of Rig~1. Their original $1280\times720$ cameras are rendered at $1920\times1080$ while preserving their fields of view. Since the simulator supports at most eight cameras, the additional fender cameras of Rigs 3 and 6 are excluded.

\subsection{Metrics}
\label{sec:suppl_metrics}

\myparagraph{IoU.}
We threshold predicted probabilities at 0.5 and compute IoU by accumulating intersections and unions over the entire evaluation split.

\myparagraph{mAP.}
For PCCR~\cite{bader2026Understanding}, we follow the nuScenes~\cite{nuscenes} mAP protocol over nine classes, matching boxes by center distance at thresholds of 0.5, 1, 2, and 4m. Evaluation ranges are limited to 50m for vehicles, 40m for two-wheelers and pedestrians, and 30m for traffic signs and lights.

\myparagraph{PDMS and EPDMS.}
Following NAVSIM-v1, predicted trajectories are tracked by an LQR controller for 4s at 10Hz in the presence of logged agents. The Predictive Driver Model Score (PDMS) is defined as
\begin{equation*}
  \mathrm{PDMS} = \mathrm{NC} \times \mathrm{DAC} \times
  \frac{5\,\mathrm{EP} + 5\,\mathrm{TTC} + 2\,\mathrm{C}}{12}.
\end{equation*}
No at-fault collision (NC) and drivable area compliance (DAC) are zero if the ego vehicle causes a collision or any corner of its bounding box leaves the drivable area, respectively. Time to collision (TTC) is zero if constant-velocity extrapolation predicts a collision within 1s, while comfort (C) is zero if acceleration, jerk, or yaw rate exceeds nuPlan~\cite{caesar2021nuplan} thresholds. Ego progress (EP) measures progress along the route centerline relative to PDM-Closed~\cite{dauner2023pdm}, clipped to 1, and defaults to 1 if PDM-Closed advances less than 5m.

NAVSIM-v1 reports PDMS on navtest~\cite{dauner2024navsim}. For the nav123d~\cite{dauner2026123D} datasets, we use the extended metric
\begin{equation*}
  \mathrm{EPDMS} = \mathrm{TLC} \times \mathrm{DDC} \times \mathrm{PDMS},
\end{equation*}
where traffic light compliance (TLC) is zero if the ego vehicle enters a lane beyond a red light. Driving direction compliance (DDC) measures the distance traveled outside all route lanes and intersections over any 1s window, scoring 1 below 2m, 0.5 below 6m, and 0 otherwise. Since WOD~\cite{waymo} provides one lane per lane group and no intersection annotations, DDC penalizes deviations from the exact route lane. Unlike NAVSIM-v2, this EPDMS formulation excludes lane-keeping and extended comfort terms.

\myparagraph{AlpaSim score.}
We evaluate closed-loop driving from the beginning of each recorded scene. The ego vehicle follows the recorded trajectory for the first 1.7s, then executes model predictions at 10Hz until the recording ends, for at most 20s. A rollout scores zero if the ego vehicle causes a collision, leaves the drivable area, or deviates laterally by more than 4m from the recorded path. Otherwise, its score is the fraction of the recorded path completed, divided by 0.8 and clipped to 1. Rollouts with recorded paths shorter than 5m receive a score of 1 unless they fail. The final score is the mean over all scenes, multiplied by 100. We apply the upstream AlpaSim~\cite{alpasim_2025} fix that prevents motion beyond the recording endpoint from being penalized as a deviation. 

\begin{table}[t]
\centering
\small
\caption{\textbf{Size of the nav123d validation sets.}
Number of scenes before and after filtering for each dataset, along with the percentage retained.}
\begin{tabular}{lrrr}
\toprule
Dataset & Val.\ scenes & Filtered & Retained (\%) \\
\midrule
nuScenes & 4\,069  & 834    & 20.5 \\
AV2      & 2\,856  & 663    & 23.2 \\
WOD      & 5\,443  & 1\,058 & 19.4 \\
\bottomrule
\end{tabular}
\label{tab:val_sizes}
\end{table}

\section{Implementation details}
\label{sec:suppl_ours}
\label{supp:method_setup}

\subsection{Architecture}
\label{sec:suppl_ours:arch}

We use DINOv2~\cite{oquab2024dinov2} as the ViT backbone, fine-tuned during both pretraining and downstream training. Input images are scaled to $[0,1]$ without ImageNet normalization. The scene tokens have $D=384$ channels, matching the width of ViT-S, while a linear layer projects ViT-B and ViT-L features to this dimension. Patch-wise Pl\"ucker rays, expressed in the rear-axle coordinate frame, are embedded using two $1\times1$ convolutions with GELU activation.

The scene tokenizer consists of a single residual block with single-head cross-attention, layer normalization applied to queries, keys, and values, and an MLP with the same hidden dimension. The BEV decoder embeds each cell center $(x,y)$ using $(x,y,x^2,y^2,\operatorname{atan2}(y,x))$, followed by batch normalization and a two-layer MLP. It then applies single-head cross-attention with learned keys $E$ and scene tokens $Z$ as values, followed by an MLP. As shown in \cref{tab:suppl_params}, the tokenizer and BEV decoder together introduce approximately 4M additional parameters beyond the ViT backbone.

\begin{table}[t]
\centering
\footnotesize

\caption{\textbf{Parameter counts of the BEV segmentation models (in millions).}
Breakdown by ViT backbone, scene tokenizer, BEV query decoder, and segmentation head, along with the total number of parameters.}
\label{tab:suppl_params}
\begin{tabular}{lccccc}
\toprule
Model & ViT & Tokenizer & Decoder & Head & Total \\
\midrule
\method-S & 22.1 & 1.8 & 1.8 & 5.6 & 31.3 \\
\method-B & 86.6 & 2.1 & 1.8 & 5.6 & 96.1 \\
\method-L & 304\phantom{.0} & 2.2 & 1.8 & 5.6 & 314\phantom{.0} \\
\bottomrule
\end{tabular}
\end{table}

\subsection{Canonical virtual cameras}
\label{sec:suppl_ours:tiles}

\paragraph{Rendering and sampling.}
Virtual-camera views are rendered directly through the source camera's lens model, supporting distorted and f-theta cameras without explicit rectification. Pixels outside the source image are filled with its mean color. Let $\theta_h$ and $\theta_v$ denote the horizontal and vertical half-fields of view of a virtual camera, and $\alpha_h$ and $\alpha_v$ those of the source camera. During pretraining, we sample one virtual view per image, with yaw $\psi$ uniformly drawn from $\pm(\alpha_h-\theta_h)$ and pitch from $\pm(\arctan(\tan\alpha_v\cos\psi)-\theta_v)$, ensuring that the view remains within the source image.

\paragraph{Virtual-camera coverage.}
At inference, each camera is covered by a grid of $N_h\times N_v$ virtual views. The number of horizontal views is $N_h=\lceil\alpha_h/\theta_h\rceil$, with yaw angles
\begin{equation*}
    \psi_i=(\alpha_h-\theta_h)
    \left(\frac{2i}{N_h-1}-1\right),
    \quad i=0,\ldots,N_h-1,
\end{equation*}
and $\psi_0=0$ when $N_h=1$. Vertical views are arranged analogously, accounting for the available vertical field of view at each yaw. The outer views reach the image boundaries, while adjacent views overlap to preserve the same tile dimensions and focal length as during training. When an elevation limit is imposed, the vertical field of view is first restricted accordingly. Segmentation and detection are fine-tuned using the same grid, with random subsets of tiles sampled during training, whereas driving uses randomly oriented views as in pretraining. The number of inference tiles for each rig is reported in \cref{tab:suppl_tile_counts}.

\paragraph{Resolution and field of view.}
The canonical focal length determines the angular resolution of the virtual views and is chosen to match the visual detail available to the baselines. For segmentation, we use 379.9px, matching nuScenes~\cite{nuscenes} images resized to 480 pixels in width. For detection, we use 549.4px, close to the baseline focal length of 552.5px on Rig~1. For driving, we use 900px, comparable to the 924px used by DrivoR~\cite{kirby2026Driving} on nuPlan~\cite{caesar2021nuplan}. Tile dimensions are multiples of DINOv2's 14-pixel patch size, with resolutions close to its 224-pixel pretraining scale. To avoid unseen viewing directions, detection tiles are restricted to the elevation range of Rig~1, while closed-loop driving tiles remain within the elevation range observed on nuPlan. These settings ensure fair comparisons and are not tuned for performance.

\begin{table}[t]
\centering
\footnotesize
\caption{\textbf{Number of inference tiles per camera rig.}
Total number of canonical virtual-camera tiles processed across all cameras of each rig for BEV segmentation, 3D detection, and end-to-end driving.
Driving counts correspond to closed-loop evaluation, where all available cameras are used.
A dash indicates that the rig is not evaluated on the corresponding task.}
\label{tab:suppl_tile_counts}
\begin{tabular}{lccc}
\toprule
Rig & Segmentation & Detection & Driving \\
\midrule
nuScenes  & 42 & -- & 65 \\
AV2       & 56 & -- & -- \\
KITTI-360 & 24 & -- & 118 \\
nuPlan    & 72 & -- & 72 \\
WOD       & 26 & -- & 18 \\
PandaSet  & 64 & -- & 106 \\
NCore     & 80 & -- & -- \\
\midrule
R1     & -- & 32 & 72 \\
R1-c6  & -- & 24 & -- \\
R1-c10 & -- & 40 & -- \\
R1-f   & -- & 72 & 160 \\
R1-r   & -- & 32 & 72 \\
R1-t   & -- & 32 & 72 \\
R2     & -- & 48 & 96 \\
R3     & -- & 60 & 96 \\
R4     & -- & 32 & 72 \\
R5     & -- & 48 & 140 \\
R6     & -- & 60 & 119 \\
R7     & -- & 36 & 107 \\
R8     & -- & 37 & 91 \\
R9     & -- & 48 & 107 \\
\bottomrule
\end{tabular}
\end{table}

\subsection{Pretraining}
\label{sec:suppl_ours:pretraining}

\myparagraph{LiDAR-grounded BEV targets.}
We use a frozen DINOv2~\cite{oquab2024dinov2} ViT-L/14 teacher to extract features from the same virtual-camera views as the student. For nuScenes~\cite{nuscenes} segmentation, where the tiles are smaller, the teacher processes them at twice the resolution and focal length. We retain up to 20k LiDAR points per sample within a range of 1-64m. Each point is assigned the L2-normalized teacher feature of its corresponding image patch. These features are averaged within each cell of a $256\times256$ BEV grid with 0.5\,m resolution and L2-normalized again to form the supervision targets.

\begin{figure*}[t]
    \centering
    \setlength{\tabcolsep}{0.6pt}
    \renewcommand{\arraystretch}{0.5}
    \newcommand{\ov}[1]{\includegraphics[width=0.163\textwidth]{fig/ovie_lidar/#1.jpg}}
    \begin{tabular}{ccc@{\hspace{5pt}}ccc}
        \footnotesize Source & \footnotesize OVIE & \footnotesize No synthesis & \footnotesize Source & \footnotesize OVIE & \footnotesize No synthesis \\[2pt]
        \ov{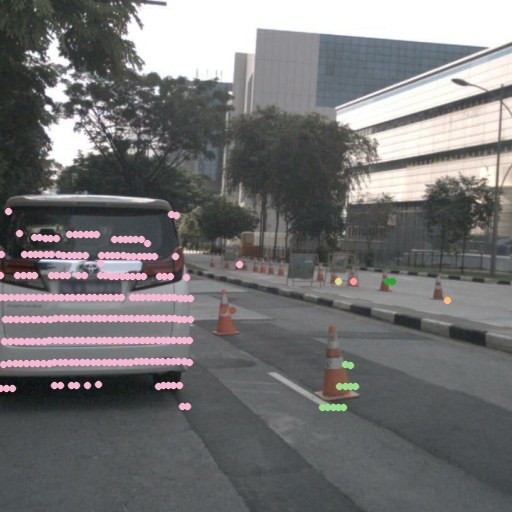} & \ov{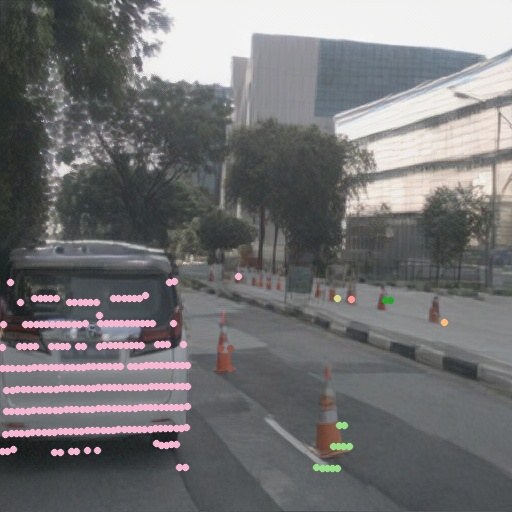} & \ov{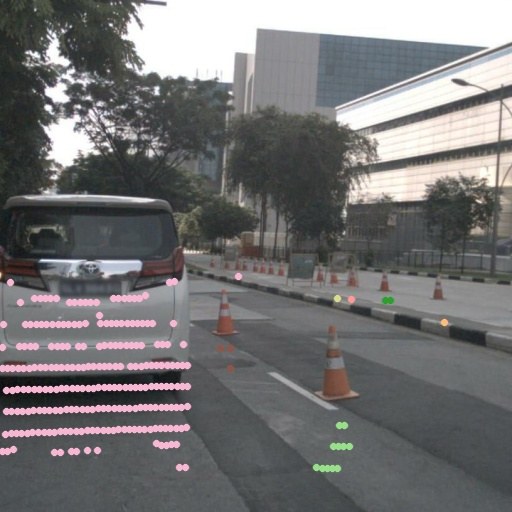} & \ov{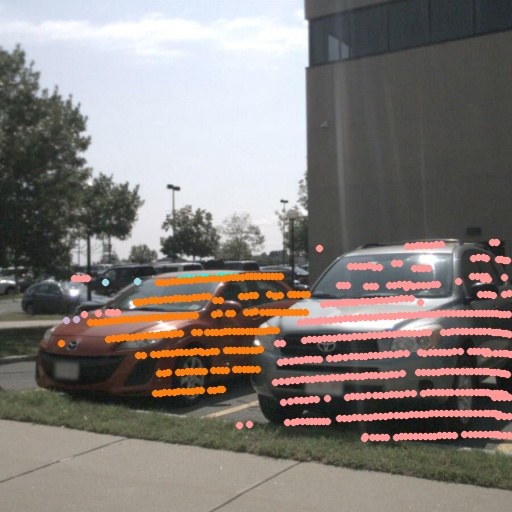} & \ov{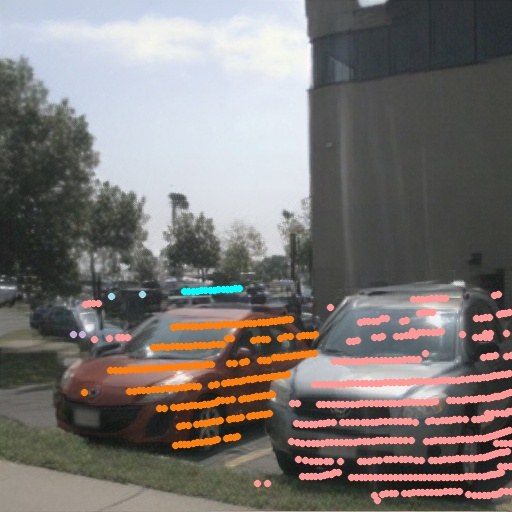} & \ov{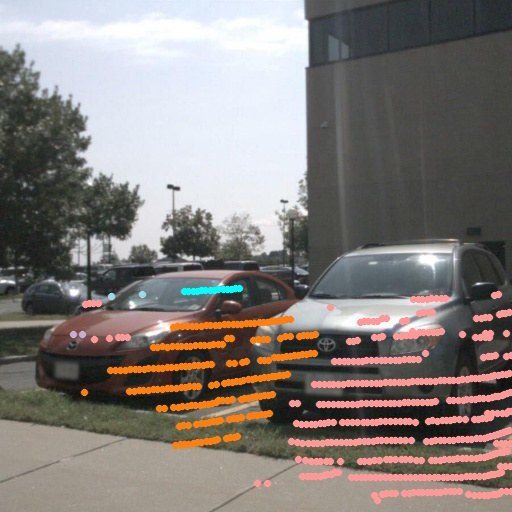} \\
        \ov{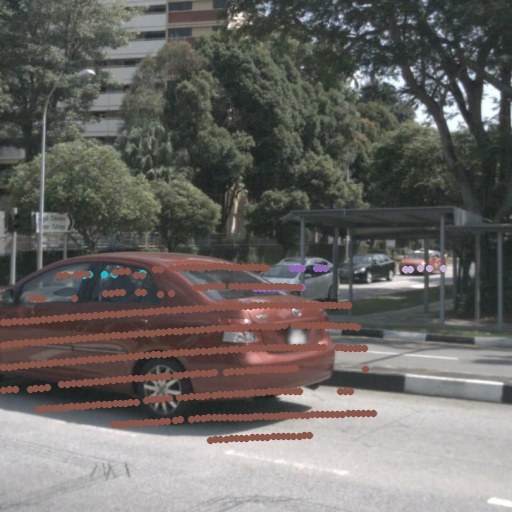} & \ov{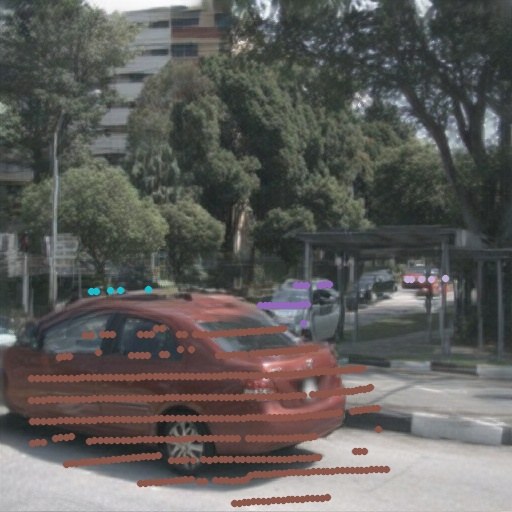} & \ov{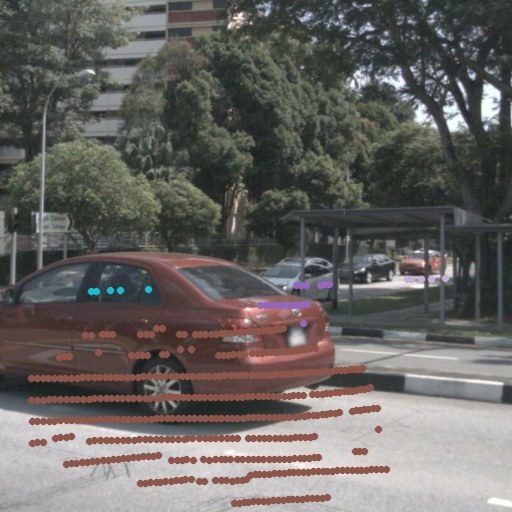} & \ov{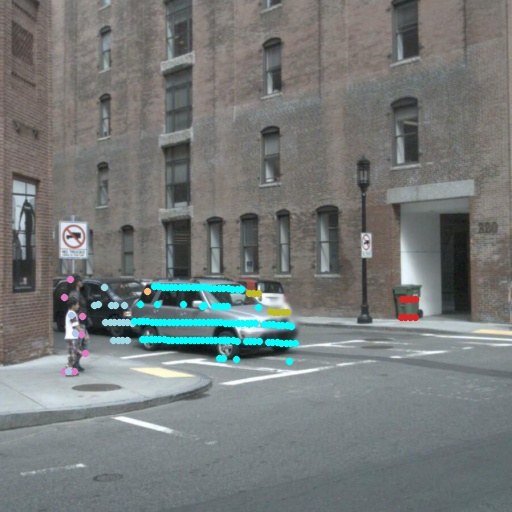} & \ov{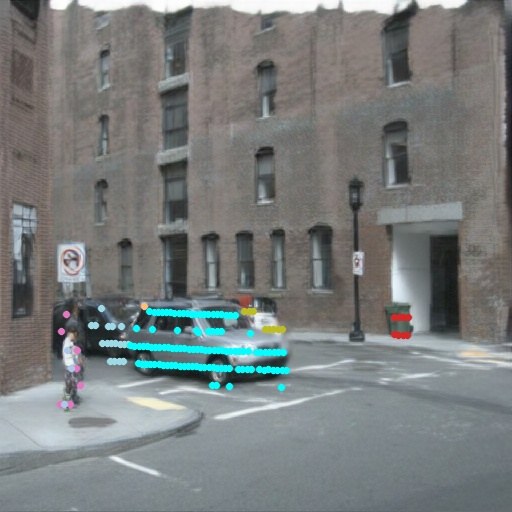} & \ov{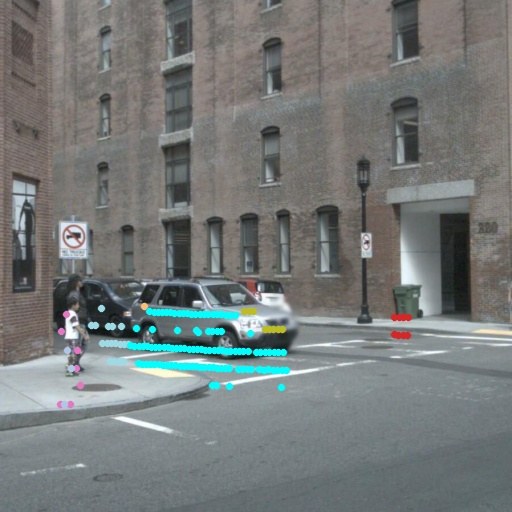} \\
    \end{tabular}
    \caption{\textbf{LiDAR-based validation of vertical camera translations synthesized by OVIE.}
A nuScenes~\cite{nuscenes} camera is translated approximately 0.6m upward to match the mounting height of its WOD~\cite{waymo} counterpart, while preserving its orientation.
LiDAR points within annotated bounding boxes are projected onto the original image (Source) and the translated viewpoint, overlaid on either the OVIE-rendered image (OVIE) or the unchanged source image (No synthesis).
Points are color-coded by object to assess geometric consistency.
All images are $512\times512$ center crops from nuScenes-mini, matching OVIE's input resolution.}
    \label{fig:ovie_lidar}
\end{figure*}

\myparagraph{Pose augmentations.}
We augment camera poses through random yaw rotations sampled uniformly from $[-180^\circ,180^\circ]$ and horizontal translations of up to 2m, applying the same transformations to LiDAR points, bounding boxes, and camera rays. To introduce vertical pose variations, we use OVIE~\cite{rahary2026one} to synthesize novel views at $512\times512$ resolution with the canonical focal length. We apply vertical translations to half of the training samples, with offsets up to $\pm1$m on nuScenes and nuPlan~\cite{caesar2021nuplan}, and target mounting heights between 0.5 and 3.5m on PCCR~\cite{bader2026Understanding}, covering configurations from sports-car bumpers to truck roofs. Since ground-truth images are unavailable at the synthesized viewpoints, we assess their consistency by projecting LiDAR points into the original and generated views, as illustrated in \cref{fig:ovie_lidar}.

\myparagraph{Optimization.}
We optimize all trainable parameters using AdamW with a weight decay of $3\cdot10^{-3}$, assigning the ViT backbone a learning rate ten times lower than the remaining modules. Training uses linear warm-up followed by cosine learning-rate decay, a batch size of 8, and mixed precision. Dataset-specific training schedules are detailed in \cref{tab:suppl_pretraining}. For nuPlan, we reserve 214 of the 1,192 trainval logs for validation, while keeping navtest~\cite{dauner2024navsim} entirely unseen during pretraining.

\begin{table}[t]
\centering
\footnotesize
\setlength{\tabcolsep}{3pt}

\caption{\textbf{Pretraining schedules across datasets.}
Number of training frames, epochs, optimization steps, learning rate (LR) for the tokenizer and BEV decoder, and warm-up duration in epochs.}
\label{tab:suppl_pretraining}
\begin{tabular}{lccccc}
\toprule
Dataset & Frames & Epochs & Steps & LR & Warm-up \\
\midrule
nuScenes & 28k & 100 & 352k & $5 \cdot 10^{-5}$ & 3 \\
PCCR & 3.8k & 370 & 175k & $10^{-4}$ & 22 \\
nuPlan & 126k & 15 & 236k & $10^{-4}$ & 1 \\
\bottomrule
\end{tabular}
\end{table}

\subsection{BEV segmentation}
\label{sec:suppl_ours:seg}

The pretrained BEV decoder produces a $200\times200$ feature map with 0.5m resolution. We freeze the normalization statistics of its BEV query embeddings to those learned during pretraining, avoiding a distribution shift caused by the smaller BEV grid. The resulting features are processed by LaRa's BEV decoder~\cite{bartoccioni2023lara}, consisting of a ResNet-18 backbone followed by a single-logit prediction head.

We fine-tune the entire model for 25 epochs using AdamW, with a batch size of 12 and weight decay of $3\cdot10^{-4}$. Learning rates are set to $2\cdot10^{-5}$ for pretrained parameters and $2\cdot10^{-3}$ for the segmentation head, with one epoch of warm-up, inverse-square-root decay $1/\sqrt{1+t/\tau}$ ($\tau=0.45$ epoch), and linear cooldown over the final two epochs. The training objective combines PointBeV's weighted cross-entropy~\cite{chambon2024pointbev} with a soft Dice loss.

During fine-tuning, we randomly select four cameras per sample and four virtual-camera tiles per camera, retaining bounding boxes with at least one corner visible in the selected views. We preserve the pose augmentations from pretraining, applying OVIE~\cite{rahary2026one} to 30\% of samples. At inference, all virtual-camera tiles are processed, resulting in a rig-dependent input budget ranging from 24 tiles on KITTI-360~\cite{kitti360} to 80 on NCore~\cite{nvidia2026paiavncore}, with 42 on nuScenes~\cite{nuscenes}.

\subsection{3D object detection}
\label{sec:suppl_det_ours}

We use a canonical focal length of 549.4px, close to the baselines' 552.5px, yielding four virtual-camera tiles per camera on Rig~1. To remain within the training distribution, tile elevations are restricted to the $\pm8.2^\circ$ range observed on Rig~1, including when evaluating rigs with wider vertical coverage.

For fine-tuning, we attach a 128-channel convolutional neck and a CenterPoint~\cite{yin2021centerpoint} detection head operating on a $128\times128$ BEV grid covering $\pm51.2$m. We train for 24 epochs with a batch size of 8, using the same learning rates and schedule as BEV segmentation and a box regression loss weight of 0.25. Each training sample uses the complete tile grids of four randomly selected cameras, with OVIE~\cite{rahary2026one} augmentation applied to 30\% of samples. At inference, we evaluate the final checkpoint using all tiles from each rig.

\subsection{End-to-end driving}
\label{sec:suppl_ours:driving}

\myparagraph{DrivoR decoder.}
We fine-tune \mbox{\method-S}, pretrained on nuPlan~\cite{caesar2021nuplan} with 256 scene tokens, using LoRA~\cite{hu2022lora} with rank 16 on the query and value projections of the tokenizer, while keeping the remaining encoder parameters frozen. We adopt the decoder, scorer, and ego encoder of DrivoR~\cite{kirby2026Driving}, which predicts 64 trajectory proposals of 8 poses at 0.5s intervals, conditioned on the current frame and ego status. Following DrivoR's training recipe, we optimize with AdamW at a learning rate of $2\cdot10^{-4}$ for 25 epochs, using a batch size of 64, a warm-up over the first 10\% of steps, and cosine decay. Each training sample contains five randomly oriented virtual-camera tiles from each of the front, left, right, and rear cameras, with GridMask augmentation but no pose augmentation. For open-loop evaluation, \method{} uses the same four cameras as DrivoR. In closed-loop evaluation, both planners process all available cameras of each rig, with tile elevations restricted to $\pm12.3^\circ$, matching the $\pm12.2^\circ$ range observed on nuPlan.

\myparagraph{GTRS-Dense decoder.}
We integrate \mbox{\method-B}, a ViT-B-based tokenizer pretrained on nuPlan using the same procedure, into the official GTRS-Dense~\cite{li2025gtrs} implementation as its image backbone. We apply the same LoRA configuration and use all eight nuPlan cameras, sampling 20 randomly oriented virtual-camera tiles per training sample. We otherwise follow the original GTRS-Dense recipe, which scores a vocabulary of 16,384 trajectories using the official PDM targets. Training uses Adam with a learning rate of $2\cdot10^{-4}$ for 20 epochs.

\subsection{Baselines}
\label{sec:suppl_baselines_all}

\paragraph{BEV vehicle segmentation.}
\label{sec:suppl_baselines}

\begin{table}[t]
\centering
\scriptsize
\setlength{\tabcolsep}{2.5pt}
\caption{\textbf{BEV vehicle segmentation at the original IoU threshold of 0.4.}
While all methods are evaluated uniformly at a threshold of 0.5 in the main paper, CVT~\cite{zhou2022cross} and GaussianLSS~\cite{Lu_2025_CVPR} originally report results at 0.4. We therefore provide their results alongside \method{} at this threshold for a direct comparison. We report published (Publ.) and reproduced (Repr.) nuScenes~\cite{nuscenes} IoU, followed by the average (Avg.) and per-dataset IoU under zero-shot cross-rig evaluation.}
\label{tab:suppl_baselines}
\resizebox{\linewidth}{!}{%
\begin{tabular}{lcc|>{\columncolor{green!15}}c|cccccc}
\toprule
 & \multicolumn{2}{c|}{In dist.} & \multicolumn{7}{c}{Out of dist.} \\
 & \multicolumn{2}{c|}{nuScenes} & & & KITTI- & nuPlan & & Panda- & \\
Method & Publ. & Repr. & Avg & AV2 & 360 & mini & WOD & Set & NCore \\
\midrule
GaussianLSS~\cite{Lu_2025_CVPR} & 38.3 & 36.7 & 14.5 & 28.8 & 2.6 & 30.2 & 8.8 & 7.8 & 8.9 \\
CVT~\cite{zhou2022cross} & 31.4 & 30.4 & 13.1 & 22.2 & 4.9 & 22.7 & 12.6 & 10.7 & 5.6 \\
\midrule
\rowcolor{blue!15}
\method-S & 39.9 & - & \cellcolor{green!15} 33.4 & 35.9 & 38.8& 36.4 & 31.6& 30.4 & 27.3 \\
\bottomrule
\end{tabular}%
}
\end{table}

All models are trained on nuScenes~\cite{nuscenes} and evaluated using the same samples, ground truth, and BEV grid described in \cref{sec:suppl_seg_eval}.
PointBeV~\cite{chambon2024pointbev} and GaussianLSS~\cite{Lu_2025_CVPR} provide pretrained checkpoints, which we evaluate directly.
The remaining methods are retrained following their official implementations and training recipes \SG{at the same image resolution and without visibility filtering}.
For BEVFormer~\cite{li2022BEVFormer}, we use the reimplementation provided by PointBeV.
CoIn3D~\cite{kuang2026CoIn3D} and UniDrive~\cite{li2025UniDrive} are adapted to vehicle segmentation by replacing their original detection or map prediction heads with a segmentation head, and trained to convergence using their official code.

For consistent evaluation, all camera images are resized to 480 pixels in width and cropped at the top to 224 rows, following the nuScenes setup. The official preprocessing of each baseline ignores the focal length as nuScenes~\cite{nuscenes} rig cameras have different focal but are resized to the same resolution. We therefore apply the same rule to the test rigs.
The perspective images of KITTI-360~\cite{kitti360} reach only 128 rows at this resolution and are padded with black rows at the bottom, while the portrait front camera of AV2~\cite{wilson2021argoverse} is resized without cropping.
Since the baselines expect pinhole images, we undistort nuPlan~\cite{caesar2021nuplan} images and rectify NCore~\cite{nvidia2026paiavncore} images while preserving their full horizontal field of view.
Images of different sizes are processed separately, and padding introduced to match the backbone stride is excluded from geometric view transformations to avoid treating padded pixels as observed regions.

CVT~\cite{zhou2022cross} and GaussianLSS originally report IoU at a probability threshold of 0.4, achieving 30.4 and 36.7, respectively, under our evaluation protocol.
For completeness, we also report out-of-distribution results at this threshold for these methods in \cref{tab:suppl_baselines}.

\paragraph{3D object detection on PCCR.}
\label{sec:suppl_det_baselines}

\begin{table}[t]
\centering
\footnotesize
\setlength{\tabcolsep}{3pt}
\caption{\textbf{Evaluation setups of the 3D object detection baselines.}
For each method in \cref{tab:tiling_pccr}, we report the source of its model weights, inference image resolution, and corresponding focal length (in pixels) on Rig~1. Methods are grouped by architecture family, as in \cref{tab:tiling_pccr}. ``Released'' denotes checkpoints provided by PCCR~\cite{bader2026Understanding} and trained on Rig~1, while ``retrained'' denotes models trained on the Rig~1 split following their original training recipes. $^\dagger$For UniDrive~\cite{li2025UniDrive}, the focal length refers to its virtual cameras.}
\begin{tabular}{lllr}
\toprule
Method & Weights & Input & Focal \\
\midrule
BEVDet~\cite{huang2021bevdet} & retrained & $384 \times 704$ & 552.5 \\
BEVFusion~\cite{liu2023bevfusion} & released  & $256 \times 704$ & 482 \\
CoIn3D~\cite{kuang2026CoIn3D} & retrained & $320 \times 704$ & 552.5 \\
UniDrive~\cite{li2025UniDrive}$^\dagger$ & retrained & $256 \times 704$ & 450 \\
\midrule
Fast-BEV~\cite{li2024fast} & released  & $320 \times 576$ & 452 \\
BEVFormer~\cite{li2022BEVFormer} & retrained & $396 \times 704$ & 552.5 \\
\midrule
CHARM3R~\cite{kumar2025charm3r} & retrained & $384 \times 704$ & 552.5 \\
MonoIA~\cite{zhang2026monoia} & retrained & $384 \times 704$ & 552.5 \\
\midrule
PETR~\cite{liu2022petr} & released  & $320 \times 800$ & 628 \\
\bottomrule
\end{tabular}

\label{tab:suppl_baselines_pccr}
\end{table}

All detectors are trained exclusively on Rig~1, with no hyperparameter selection based on the other rigs, and evaluated using the official PCCR~\cite{bader2026Understanding} scoring protocol.
We use the BEVFusion~\cite{liu2023bevfusion}, Fast-BEV~\cite{li2024fast}, and PETR~\cite{liu2022petr} checkpoints released with PCCR.
The remaining methods are retrained using their official implementations and training recipes, adapted to PCCR's nine classes and evaluation ranges.
They process Rig~1 at a focal length of 552.5px, matching the PCCR BEVDet~\cite{huang2021bevdet} configuration.

Following its original protocol, UniDrive optimizes its canonical virtual rig using CMA-ES and the camera calibrations of all 14 rigs.
For the monocular detectors CHARM3R~\cite{kumar2025charm3r} and MonoIA~\cite{zhang2026monoia}, predictions from individual cameras are transformed into the ego-vehicle frame and merged using class-wise non-maximum suppression across cameras.

\paragraph{End-to-end driving.}
\label{sec:suppl_driving}

Except for VR-Drive, all baselines in \cref{tab:benchmark_navsim_v1_small} use their released NAVSIM-v1 checkpoints and are evaluated through the authors' official agents.
All planners use camera inputs only, except DiffusionDrive~\cite{liao2025diffusiondrive}, which additionally uses LiDAR, and the ego-status MLP, which requires no sensor input.

Since VR-Drive~\cite{cho2025VRDrive} does not release a NAVSIM~\cite{dauner2024navsim} model, we reproduce its training strategy using the released SparseDriveV2~\cite{sun2026sparsedrivev2} planner, fine-tuned for 10 epochs.
VR-Drive originally fine-tunes a SparseDrive-based planner on nuScenes; SparseDriveV2, its successor, is the closest available architecture for NAVSIM.
During half of the training iterations, we augment the camera rig with vertical translations of up to 1.1m upward or 0.7m downward, pitch rotations, and forward translations.
A jointly trained feed-forward Gaussian splatting module renders images from the augmented viewpoints.
As our benchmarks evaluate individual frames, we omit VR-Drive's temporal memory.

For cross-rig evaluation, planners trained on nuPlan select cameras from each target rig according to their viewing directions.
Front and side views are assigned cameras oriented within $80^\circ$ of the forward direction, while rear views require cameras within $80^\circ$ of the backward direction.
DrivoR~\cite{kirby2026Driving} and GTRS-Dense~\cite{li2025gtrs} use four and three fixed camera views, respectively; if no suitable camera is available, the corresponding input is replaced with a black image. This is the planners' native fixed-slot behaviour.
This occurs, for example, for the center view on Rig~2 and the side views on KITTI-360 and Rig~5.
In contrast, SparseDriveV2 and VR-Drive process all cameras oriented within $80^\circ$ of the forward direction, using their respective calibrations.

\section{Additional results and analyses}
\label{sec:suppl_results}

\subsection{Ablations}
\label{sec:suppl_ablations}

Each row of \cref{tab:ablations} (of the main paper) modifies a single component of \mbox{\method-S} across pretraining and fine-tuning, while keeping the remaining settings unchanged.

\myparagraph{Pretraining.}
Without distillation, the tokenizer and BEV decoder are randomly initialized and trained to convergence for 100 epochs at a learning rate of $2\cdot10^{-4}$, retaining the pose augmentations. This isolates the contribution of distillation.

\myparagraph{Virtual cameras.}
We replace canonical virtual cameras with the baseline preprocessing: images are resized to 448 pixels in width and cropped to 224 rows from the top. Pretraining uses one full image per sample, fine-tuning uses four cameras to match the pixel count of \method's 16 tiles, and inference uses all available cameras. For focal-length augmentation, we adopt CoIn3D's zoom with a uniformly sampled factor in $[0.94,1.4]$.

\myparagraph{Pooling.}
We replace max pooling with mean pooling, both for aggregating virtual-camera tiles and for mixing views during pretraining.

\begin{figure*}[t]
    \centering
    \input{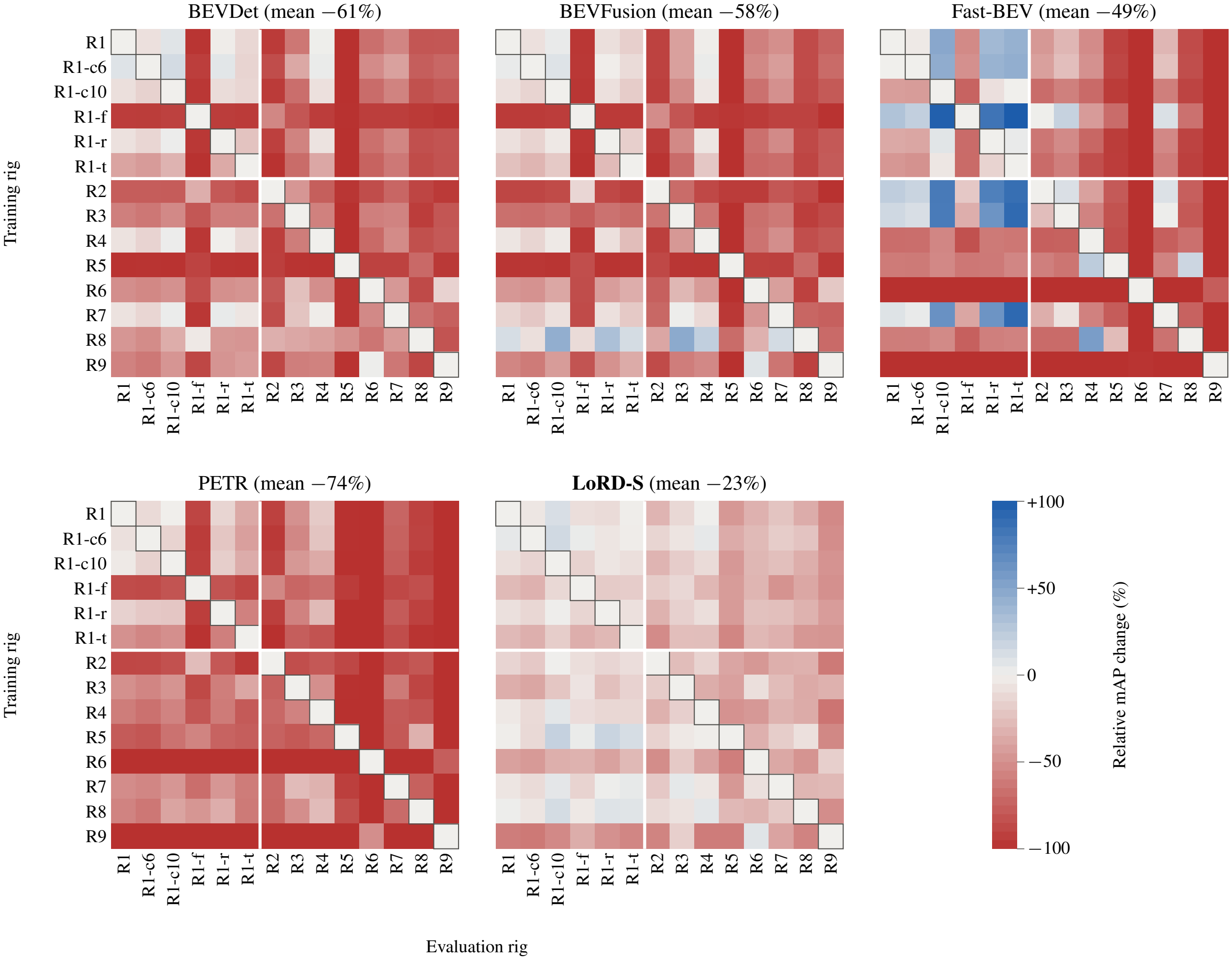}
    \caption{
\textbf{Relative cross-rig mAP degradation on PCCR.}
Each heatmap shows the relative mAP change, $100\times(\mathrm{mAP}_{i\to j}-\mathrm{mAP}_{i\to i})/
\mathrm{mAP}_{i\to i}$, when training on rig $i$ (rows)
and evaluating on rig $j$ (columns), with rig names
following \cref{tab:pccr_rigs}.
Outlined diagonal cells indicate in-domain evaluation,
while panel titles report the mean change across
off-diagonal cells.
Colors are clipped to $\pm100\%$, with $-100\%$
corresponding to zero mAP.
White lines separate Rig~1 and its five variants
from the remaining rigs.
Results for BEVDet~\cite{huang2021bevdet}, BEVFusion~\cite{liu2023bevfusion}, Fast-BEV~\cite{li2024fast}, and PETR~\cite{liu2022petr}
are taken from PCCR~\cite{bader2026Understanding}, while \method-S follows
\cref{tab:tiling_pccr}, with separate pretraining
and fine-tuning for each training rig.
}
    \label{fig:cross_rig_degradation}
\end{figure*}

\subsection{Cross-rig degradation on PCCR}
\label{sec:suppl_xrig}

\Cref{fig:cross_rig_degradation} extends the comparison in \cref{tab:tiling_pccr} to all 14 PCCR~\cite{bader2026Understanding} training rigs, using the published results of PCCR's four baselines. Across unseen rigs, \method{} exhibits only a 23\% average relative mAP drop, compared with 49-74\% for the baselines, achieving 17.8 mAP on average versus 3.6-6.9.

\subsection{Closed-loop scores per rig}
\label{sec:suppl_closed_loop}

\Cref{tab:alpasim_nuplan_rigs_all} reports the per-rig scores
shown in \cref{fig:alpasim_spider}, including VR-Drive~\cite{cho2025VRDrive}.
The largest performance drops occur on rigs with substantial
focal-length shifts, highlighting the sensitivity to camera intrinsics.

\subsection{Runtime}
\label{sec:suppl_runtime}

\begin{table*}[t]
  \centering
  \scriptsize
  \setlength{\tabcolsep}{1.75pt}
  {
  \caption{
\textbf{Closed-loop AlpaSim results across camera rigs.} Full numerical results corresponding to the spider plot in Fig.4.
AlpaSim~\cite{alpasim_2025} scores on 1,485 navtest~\cite{dauner2024navsim} scenes per rig, rendered with the camera configurations described in \cref{sec:suppl_alpasim}.
PCCR~\cite{bader2026Understanding} rig names follow \cref{tab:pccr_rigs}, and Avg.\ denotes the mean across all 17 rigs.
Camera inputs used by each model are detailed in \cref{sec:suppl_ours:driving,sec:suppl_driving}.
Best result per column in bold.
}
  \label{tab:alpasim_nuplan_rigs_all}
  
  \begin{tabular}{l|>{\columncolor{green!15}}c|>{\columncolor{black!15}}ccccccccccccccccc}
    \toprule
    Method & Avg. & nuPlan & nuScenes & PandaSet & KITTI-360 & WOD & R1 & R1-f & R1-r & R1-t & R2 & R3 & R4 & R5 & R6 & R7 & R8 & R9 \\
    \midrule
    VR-Drive~\cite{cho2025VRDrive} & 80.8 & 85.9 & 85.1 & 84.3 & 80.6 & 83.8 & 79.8 & 78.0 & \textbf{81.0} & 82.5 & 73.3 & 82.1 & 79.9 & 75.1 & 81.7 & 80.4 & 77.1 & 82.6 \\
    \midrule
    GTRS-D~\cite{li2025gtrs} & 72.3 & 81.3 & 80.3 & 72.5 & 79.9 & 70.4 & 74.3 & 75.8 & 75.0 & 78.7 & 54.3 & 85.7 & 74.6 & 60.0 & 69.2 & 71.9 & 56.9 & 69.0 \\
    \rowcolor{blue!15}
    \method{}-B (GTRS-D dec.) & \cellcolor{green!15} 81.3 & \cellcolor{black!15} 85.0 & 84.6 & 82.6 & 82.4 & 81.2 & \textbf{80.6} & 78.8 & 80.7 & 81.5 & 76.2 & 82.2 & \textbf{80.2} & 81.9 & 79.8 & 82.5 & 81.8 & 80.4 \\
    \midrule
    DrivoR~\cite{kirby2026Driving} & 78.5 & \textbf{88.3} & \textbf{89.3} & 85.8 & 68.2 & 84.8 & 80.1 & 69.5 & 79.8 & \textbf{84.6} & 57.9 & 82.5 & 79.6 & 75.2 & 79.7 & 73.3 & 75.0 & 80.2 \\
    \rowcolor{blue!15}
    \method{}-S (DrivoR dec.) & \cellcolor{green!15} \textbf{84.3} & \cellcolor{black!15} 86.5 & 87.3 & \textbf{87.1} & \textbf{86.7} & \textbf{86.9} & 80.5 & \textbf{81.0} & 78.3 & 82.5 & \textbf{80.1} & \textbf{86.0} & 80.0 & \textbf{85.9} & \textbf{86.7} & \textbf{83.8} & \textbf{86.0} & \textbf{87.0} \\
    \bottomrule
  \end{tabular}}
\end{table*}

\Cref{tab:runtime_detailed} reports the runtime of each image-processing stage, measured using the same randomly initialized DINOv2~\cite{oquab2024dinov2} ViT-S/14 in bf16 on a single L40S GPU. DrivoR~\cite{kirby2026Driving} and \method{} without virtual cameras resize images to $672\times1148$, whereas \method{} generates $224\times448$ virtual-camera tiles, nine per camera.

For DrivoR's four-camera setup, the resulting 36 tiles contain 17\% more patches than the full images but require 45\% fewer operations. The total processing time is 17.6ms per frame, compared with 16.6ms for DrivoR and 17.9ms for \method{} without virtual cameras. 
Virtual-camera rendering runs in the data loader concurrently with GPU computation, introducing no additional training latency. 

\begin{table*}[t]
\centering
\footnotesize
\setlength{\tabcolsep}{5pt}
\caption{
\textbf{Inference-time breakdown of the image branch.}
Measurements for one multi-camera frame using DrivoR's four-camera setup.
Views denotes the number of full images or virtual-camera tiles processed by the ViT, Patches the total number of ViT patches, and Tokens the final scene tokens passed to the planner.
Warp measures image resizing or virtual-camera rendering, Pl\"ucker the computation of ray embeddings, ViT the visual feature extraction, and Tok.\ the scene tokenization and pooling.
Net.\ measures the ViT and tokenizer jointly, while Total reports the overall image-branch latency.
Times are medians in milliseconds; Mem.\ denotes peak GPU memory (GB), and GFLOPs the computational cost.
Canonical focal lengths are indicated in parentheses.
}
\begin{tabular}{lrrrrrrrrrrr}
\toprule
 & & & & \multicolumn{6}{c}{Time (ms)} & & \\
\cmidrule(lr){5-10}
Model & Views & Patches & Tokens & Warp & Pl\"ucker & ViT & Tok. & Net. & Total & Mem. & GFLOPs \\
\midrule
DrivoR~\cite{kirby2026Driving} & 4 & 15{,}744 & 64 & 1.16 & -- & 15.9 & -- & 16.0 & 16.6 & 0.63 & 1{,}834 \\
\method{} w/o virtual cam. & 4 & 15{,}744 & 256 & 1.15 & 0.56 & 15.9 & 0.80 & 16.6 & 17.9 & 0.65 & 1{,}843 \\
\method{} & 36 & 18{,}432 & 256 & 2.78 & 0.55 & 13.6 & 1.17 & 14.6 & 17.6 & 0.70 & 1{,}013 \\
\bottomrule
\end{tabular}
\label{tab:runtime_detailed}
\end{table*}

\section{Qualitative results}
\label{sec:suppl_qualitative}

\subsection{BEV segmentation}
\input{fig/qualitative_seg}

\Cref{fig:qualitative_seg} compares representative models from each family in \cref{tab:seg_nuscenes}, alongside \mbox{\method-S}, on validation samples from five datasets.
On nuScenes~\cite{nuscenes}, the training rig, all methods recover similar vehicles, but their behavior diverges on unseen rigs.
FIERY~\cite{hu2021fiery}, which relies on depth estimates learned from nuScenes cameras, produces false positives along the road and misses most vehicles on PandaSet~\cite{pandaset} and KITTI-360~\cite{kitti360}.
LaRa~\cite{bartoccioni2023lara}, whose cross-attention learns camera-specific spatial correspondences, fails to detect vehicles on KITTI-360 and produces fragmented predictions on PandaSet and WOD~\cite{waymo}.
PointBeV~\cite{chambon2024pointbev} maintains spatial alignment through calibration-based projection but misses more vehicles on KITTI-360 and WOD.
CoIn3D~\cite{kuang2026CoIn3D} preserves vehicle shapes but introduces localization errors of several metres.
In contrast, \mbox{\method-S} consistently recovers most visible vehicles across rigs.
On KITTI-360 and WOD, the absence of rear cameras prevents all methods from detecting vehicles behind the ego vehicle.

\subsection{3D object detection}
\input{fig/qualitative_det}

\Cref{fig:qualitative_det} compares representative detectors from each family in \cref{tab:tiling_pccr}, alongside \mbox{\method-S}, on the same PCCR~\cite{bader2026Understanding} scene rendered with four camera rigs. On Rig~1, the training configuration, the methods correctly match 6-9 of the 12 road users within 20m, but their performance degrades on unseen rigs. PETR~\cite{liu2022petr}, whose global attention is learned for Rig~1, matches only 4 road users on Rig~2 and none on Rigs~5 and~6. On Rig~2, BEVFormer~\cite{li2022BEVFormer} and \mbox{\method-S} each match 6 road users, compared with 5 for CoIn3D~\cite{kuang2026CoIn3D} and 3 for CHARM3R~\cite{kumar2025charm3r}. The differences become more pronounced on Rig~5, whose four low-mounted cameras differ substantially from Rig~1: CoIn3D matches no road users, BEVFormer and CHARM3R match 3 each, while \mbox{\method-S} matches 5. On Rig~6, where the higher-mounted LiDAR annotates an additional road user, \mbox{\method-S} matches 6 of 13, compared with 5 for CoIn3D and CHARM3R and 3 for BEVFormer.

\subsection{End-to-end driving}
\begin{figure}[t]
  \centering
  \includegraphics[width=\columnwidth]{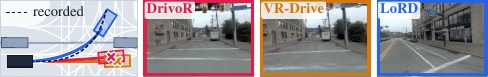}\\[2pt]
  \includegraphics[width=\columnwidth]{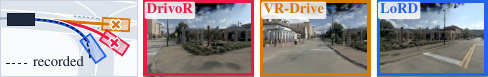}\\[2pt]
  \includegraphics[width=\columnwidth]{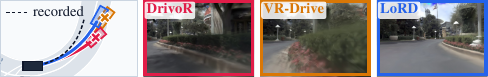}\\[2pt]
  \includegraphics[width=\columnwidth]{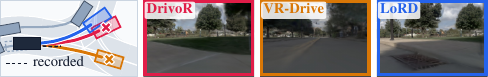}
  \caption{
\textbf{Additional closed-loop rollouts across three camera rigs.}
From top to bottom: a left and a right turn on KITTI-360, a left curve on PCCR rig R1-f, and a fork on PCCR rig R7.
Left: top-down views showing the initial ego position (black), recorded trajectory (dashed), and model trajectories colored to match their image borders.
Right: front-camera views of DrivoR~\cite{kirby2026Driving} and VR-Drive~\cite{cho2025VRDrive} at failure, and \method{} at the end of its successful rollout.
}
  \label{fig:suppl_qualitative_closed_loop}
\end{figure}

\begin{figure}[t]
  \centering
  \includegraphics[width=\columnwidth]{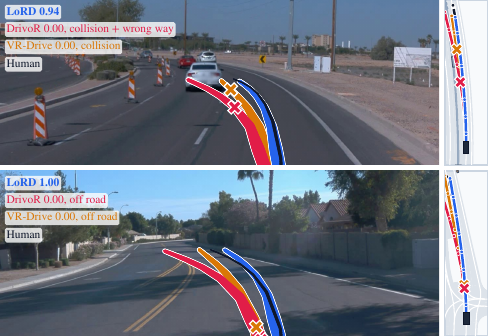}
  \caption{
\textbf{Zero-shot open-loop planning on WOD.}
Two scenes from the WOD~\cite{waymo} validation set of nav123d~\cite{dauner2026123D}.
Left: front-camera views with predicted trajectories from \method{}, DrivoR~\cite{kirby2026Driving}, and VR-Drive~\cite{cho2025VRDrive}, alongside the recorded trajectory (Human), projected onto the road.
Labels report each plan's EPDMS and, where applicable, the failure criterion.
Right: top-down views with the ego vehicle at the bottom.
Crosses indicate the first waypoint where a trajectory causes a collision or leaves the drivable area.
}
  \label{fig:suppl_qualitative_open_loop}
\end{figure}

\Cref{fig:suppl_qualitative_closed_loop} presents additional closed-loop rollouts on KITTI-360 and PCCR rigs R1-f and R7. Consistent with \cref{fig:qualitative_planning}, the baselines understeer or take incorrect branches, whereas \method{} trajectory is close to the human path.
\Cref{fig:suppl_qualitative_open_loop} shows two open-loop WOD~\cite{waymo} scenarios where both baselines predict trajectories that lead to collisions or road departures. While their predicted trajectories deviate to the left, \method{} remains close to the recorded path.

\end{document}